\pdfoutput=1

\documentclass[preprint,12pt]{elsarticle}

\usepackage{amssymb}
\usepackage{amsmath}
\usepackage{textcomp}
\usepackage{subcaption}
\usepackage{booktabs}
\usepackage{siunitx}
\usepackage{url} 

\usepackage{lineno}

\makeatletter
\def\ps@pprintTitle{%
  \let\@oddhead\@empty \let\@evenhead\@empty
  \def\@oddfoot{\reset@font\hfil\thepage\hfil}%
  \let\@evenfoot\@oddfoot}
\makeatother

\begin{document}

\begin{frontmatter}

\title{Towards Regional Solar Power Modelling with High-Resolution Cloud Mapping from Satellite and All-Sky Imagery}

\author[1,2]{Quentin Paletta\corref{cor1}}
\ead{quentin.paletta@esa.int}
\cortext[cor1]{Corresponding author}

\author[3]{Max Aragon}
\author[1]{Peter Naylor}
\author[2]{Michael Eisinger}

\affiliation[1]{organization={$\Phi$-lab, ESRIN, European Space Agency},
               city={Frascati},
               country={Italy}}

\affiliation[2]{organization={Climate Office, ECSAT, European Space Agency},
               city={Harwell},
               country={United Kingdom}}

\affiliation[3]{organization={O.~I.~E. -- Centre Observation, Impacts, Energy, MINES ParisTech -- PSL Research University},
               city={Sophia Antipolis},
               country={France}}

\begin{abstract}
All-sky cameras and geostationary (GEO) satellites are essential measurement means for monitoring changing cloud conditions, on which solar power nowcasting heavily relies. However, georeferencing clouds from distorted sky images is difficult, and the spatiotemporal resolution of weather satellites (\SIrange{5}{15}{\minute}, \SIrange{1}{5}{\kilo\metre}) limits practical applications such as hyperlocal solar nowcasting. While low Earth orbit (LEO) satellites offer superior imaging capabilities, their low revisit times (hours to days) restrict their use in short-term regional cloud models. To address these challenges, we introduce BlueMirror, a neural network trained to predict LEO satellite-like cloud field views from ground-based sky camera images. Supervised using Sentinel-2 reflectance images, which characterise cloud optical properties, and cloud masks, which locate clouds and cloud shadows, BlueMirror effectively handles complex cloud patterns and lens distortion, enabling local atmospheric monitoring with resolutions of seconds and, at native input resolution, decametres, far exceeding the properties of GEO satellites. On an independent, year-long test set, BlueMirror reconstructs reflectance with a correlation of 0.85 and cloud masks with an F1 score of 0.90, with an error that increases approximately linearly with distance from the camera system up to \SIrange{8}{9}{\kilo\metre}. By integrating data from sky camera networks into a single, coherent view, this approach may enable real-time, high-resolution cloud monitoring across large areas. The predicted cloud fields could serve as inputs to surface solar irradiance retrieval algorithms, or the model could be adapted to predict resulting irradiance maps directly from sky camera images, opening two complementary pathways towards regional solar nowcasting and improved monitoring of distributed solar energy production.
\end{abstract}


\end{frontmatter}

\section{Introduction}
\label{sec:intro}

The rapid expansion of solar photovoltaic (PV) generation is a cornerstone of the global energy transition \citep{IEA2024Renewables}, yet the inherent variability of solar resources poses a critical challenge for grid operators and energy traders \citep{ueckerdt2015analyzing}. This rapid, decentralised growth of PV capacity is outpacing the deployment of dedicated irradiance monitoring infrastructure, so methods that extract more value from already-installed sensors are directly relevant to a cost-effective energy transition. On a short-term time scale, accurate forecasting of surface solar irradiance at regional and hyperlocal scales requires a precise characterisation of cloud dynamics, whose spatial and temporal variability directly modulates irradiance fluctuations \citep{palettaAdvancesSolarForecasting2023}.

Two principal remote sensing systems support operational cloud monitoring used in solar power modelling. Geostationary (GEO) meteorological satellites, stationed around \SI{36000}{\kilo\metre} above the equator, provide continuous hemispheric coverage for operational satellite solar products thanks to the Heliosat family of methods \citep{Cano1986_Heliosat}, later extended to Heliosat-2 \citep{Rigollier2004_Heliosat2} and to operational products such as those of the Satellite Application Facility on Climate Monitoring (CM~SAF) \citep{schroedter2022surface} and the Copernicus Atmosphere Monitoring Service (CAMS) \citep{qu2017fast}, but at a coarse spatiotemporal resolution (\SIrange{3}{5}{\kilo\metre}, \SIrange{5}{15}{\minute}) that is insufficient for hyperlocal solar nowcasting \citep{menzelChapterHistoryGeostationary2020, schmetzINTRODUCTIONMETEOSATSECOND2002}. Successive missions such as Meteosat Third Generation (MTG, \SI{1}{\kilo\metre}, \SI{10}{\minute}) progressively improve this capability \citep{holmlundMeteosatThirdGeneration2021}, yet remain too coarse to resolve the cloud structures driving short-term irradiance variability over individual solar installations. Low Earth orbit (LEO) satellites address this resolution deficit: Sentinel-2, for instance, images clouds at \SI{10}{\metre} with full spectral fidelity. However, their orbital revisit time of several days renders them impractical as the primary source of real-time cloud monitoring \citep{eyreAssimilationSatelliteData2022}.

Upward-pointing hemispherical sky cameras \citep{nieOpensourceSkyImage2024} complement satellite observations by providing continuous, high-frequency observations of the local cloud field at acquisition rates of up to 1\,Hz. Their dense temporal sampling makes them natural candidates for short-term solar forecasting \citep{kazantzidisShorttermForecastingBased2017a}, and growing networks of ground-based cameras are extending their spatial reach \citep{schmidt2025eye2sky}. However, extracting accurate georeferenced cloud fields from hemispherical imagery remains challenging: fish-eye lens distortion, uncertain cloud heights and the absence of co-registered reference data impede the application of supervised learning approaches to cloud field reconstruction \citep{nouriCloudHeightTracking2019}. Without a georeferenced cloud field, it is challenging to aggregate observations from multiple cameras into a coherent regional view or to convert cloud field estimates into quantitative irradiance maps.

Recent machine learning approaches have substantially advanced cloud detection and motion prediction from sky images \citep{palettaAdvancesSolarForecasting2023}. Yet the lack of reference data on two- and three-dimensional cloud distributions limits supervised methods to the immediate vicinity of a single camera, preventing the learning of a mapping to a common geographic coordinate system. This gap, between the real-time stream of sky camera observations and the high-resolution, georeferenced cloud products needed for regional solar applications, has remained largely unaddressed. We address it with BlueMirror, a neural network that learns this mapping directly from data, providing a concrete route from existing ground-based hardware to the high-resolution cloud information that regional solar-power monitoring and nowcasting require.

Such a route matters because sky cameras alone only characterise the sky visible from their own location, whereas most distributed PV capacity sits away from any given sensor. Installing a dedicated sensor at every rooftop or small-scale solar asset is impractical, and, to the best of our knowledge, very few existing studies model solar power at sites away from the camera \citep{Dissawa2021}. Among more than 140\,000 utility-scale solar assets detected globally, \SI{91.8}{\percent} lie within \SI{5}{\kilo\metre} of another asset \citep{song2026global}, so a method that extends usable cloud information a few kilometres beyond a single sensor, as BlueMirror does by mapping onto a georeferenced satellite-like coordinate system rather than a camera-centric view, is directly relevant to cross-asset solar modelling at scale.

\begin{figure*}[htbp]
\centering
\includegraphics[width=\textwidth]{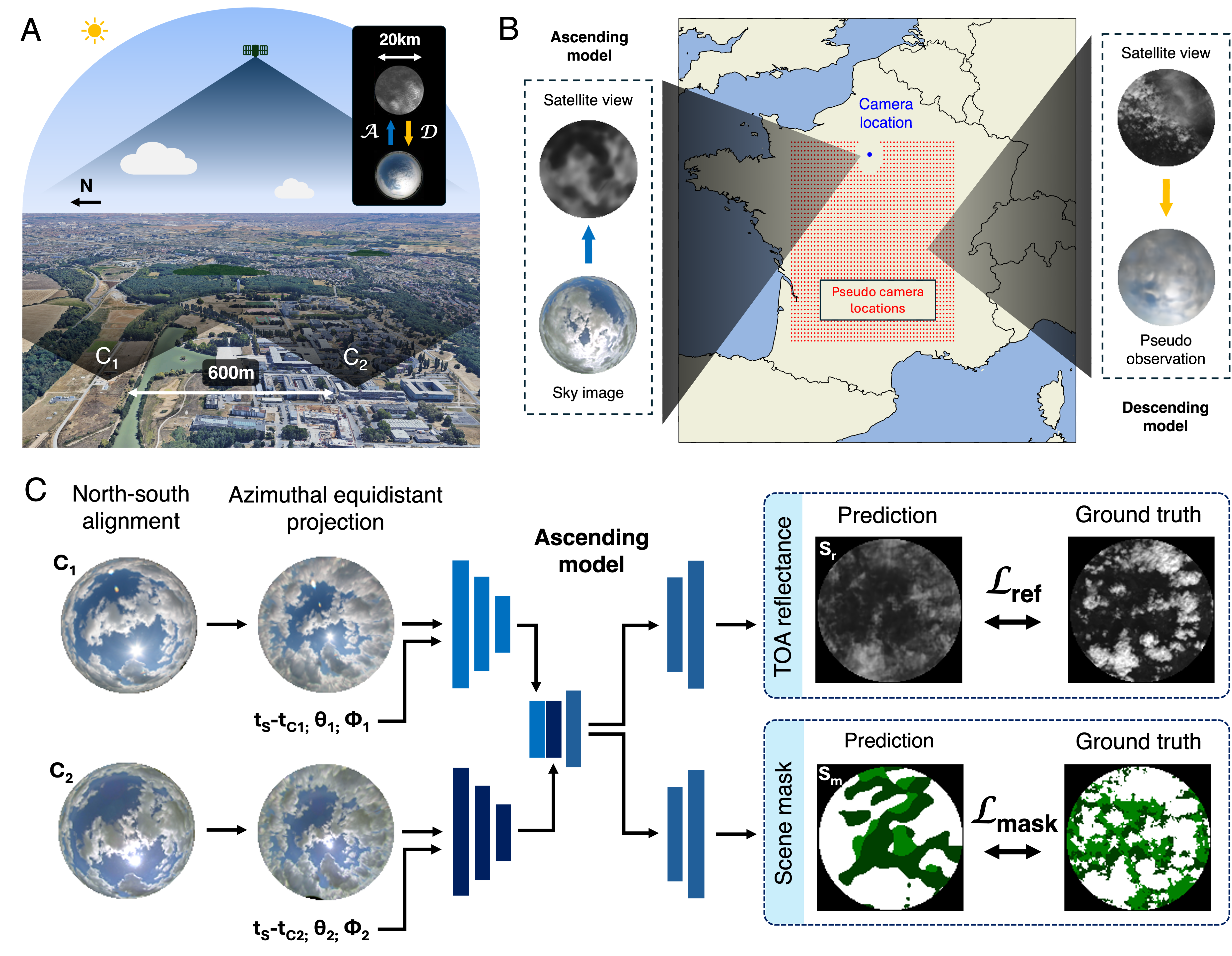}
\caption{Overview of the BlueMirror approach combining sky and LEO satellite images to enhance cloud monitoring. (A) Illustration of the experimental setup located at the SIRTA (Site Instrumental de Recherche par T\'el\'ed\'etection Active) atmospheric observatory. Co-temporal and collocated cloud observations are obtained by capturing sky images (bottom view) precisely matching satellite flyovers (top view). Two deep learning models, the camera-to-satellite Ascending model and the satellite-to-camera Descending model, are trained to learn a mapping between the satellite and the stereo sky camera views ($\text{c}_1$, $\text{c}_2$). (B) Once trained on the base set of paired observations, the two models are applied to generate simulated samples from unpaired sky or satellite images. Pseudo-sky-images are predicted from satellite images collected over a rectangular grid of points indicated by red dots. Pseudo-satellite-images are inferred from sky images acquired by the actual camera system during day time (07:00 to 20:00\,UTC) without a satellite revisit. (C) Deep learning architecture used to predict the satellite view from stereoscopic cloud observations acquired by ground-level sky cameras (Ascending model). The Descending model follows a similar architecture with a single encoder fed with top-of-atmosphere (TOA) reflectance observations to predict the corresponding sky camera views. The resulting georeferenced cloud fields open two pathways to solar-energy applications (Sect.~\ref{sec:discussion}): as direct inputs to satellite-based irradiance retrieval algorithms, or, by adapting the same architecture, as direct predictors of irradiance maps from sky-camera images alone. All sky images shown from SIRTA atmospheric station and 3D graphic in (A) from Google, Landsat / Copernicus, Airbus, Data SIO, NOAA, U.S. Navy, NGA, GEBCO.}
\label{fig:bluemirror}
\end{figure*}

To address this challenge, we introduce BlueMirror, an encoder--decoder neural network trained to synthesise LEO satellite-like cloud fields from pairs of ground-level sky camera images (Fig.~\ref{fig:bluemirror}A). The training dataset was augmented using semi-supervised learning by labelling unpaired sky and satellite images, with the aim of overcoming the low frequency of satellite flyovers that limits the availability of training samples (Fig.~\ref{fig:bluemirror}B). Once trained, this neural network supervised by high-resolution satellite observations has the potential to predict the local cloud field (Top of Atmosphere reflectance and cloud masks) at a spatiotemporal resolution of a few seconds and, at native input resolution, decametric ($\sim$\SI{10}{\metre} for Sentinel-2, although in this study inputs were downscaled to \SI{156.25}{\metre}/pixel to control overfitting on the base training set, Sect.~\ref{sec:methods}) (Fig.~\ref{fig:bluemirror}C), which would far exceed the capabilities of geostationary satellites. The georeferenced cloud products generated by BlueMirror open two complementary routes to surface solar irradiance estimation. In the first, the predicted cloud fields serve as direct inputs to high-resolution irradiance retrieval methods such as HeLEOsat \citep{vanNeerbos2026HeLEOsat}, which derives surface solar irradiance from Sentinel-2 cloud observations. In the second, the model architecture can be adapted to predict irradiance maps directly from sky camera images, integrating cloud detection and irradiance estimation into a single end-to-end pipeline. Beyond these monitoring applications, the same framework can be extended to forecast future cloud states by conditioning the model on sky camera images acquired prior to the target time, directly addressing the solar nowcasting (very short-term forecasting) task that motivates this work. By aggregating outputs from distributed camera networks, this approach could enable the construction of real-time, high-resolution cloud and irradiance maps over large areas, with direct relevance to the management of solar energy systems and to the assimilation of cloud observations into weather forecasting models \citep{pinnington_aifs}. To the best of our knowledge, this is the first framework to learn a direct, supervised mapping between ground-based all-sky imagery and LEO satellite-native cloud products, and the first to use bidirectional self-training to overcome the resulting scarcity of naturally co-registered training pairs.

\section{Data and Methods}
\label{sec:methods}

\subsection{Data acquisition and preprocessing}

The \textit{in situ} data used in this study have been collected at SIRTA (Site Instrumental de Recherche par T\'el\'ed\'etection Active), an atmospheric observatory located in Palaiseau (France). This CloudNet station \citep{illingworthCloudnetContinuousEvaluation2007a} is one of the rare sites operating more than one sky cameras \citep{nieOpensourceSkyImage2024}. Section~\ref{section:skyimages} describes the sky image data collection and preprocessing techniques in more details. Corresponding satellite images are provided by the Sentinel-2 mission which consists of two polar-orbiting satellites placed in the same sun-synchronous orbit at \SI{786}{\kilo\metre} altitude with an orbital swath width of \SI{290}{\kilo\metre}. The multi-spectral instrument (MSI) onboard Sentinel-2 satellites has 13 spectral bands. Here, only the second band (\SI{492}{\nano\metre}) was included in the modelling to focus on clouds rather than on the surface elements. Moreover, the Level-1C product of Sentinel-2, i.e. orthorectified top-of-atmosphere (TOA) reflectance values, was preferred since it does not include atmospheric corrections contrary to the Level-2A product \citep{main-knornSen2CorSentinel22017}. More information about satellite and sky camera data can be found in \ref{section:sentinel2} and~\ref{section:skyimages}.

The cloud observations from sky cameras and satellites used in this work were anti-aliased and downscaled to $128\times128$ pixels over the $\sim$\SI{20}{\kilo\metre} camera field of view, which resulted in a ground resolution of $\SI{20}{\kilo\metre}/128\,\text{px} = \SI{156.25}{\metre}$/pixel for satellite images. This downscaling was a deliberate choice to control overfitting on the relatively small base training set (Sect.~\ref{sec:augmentation_results}), not a resolution ceiling of the method, since the native resolution of the input data (up to $1024\times1024$ pixels for sky images and \SI{10}{\metre} for Sentinel-2) is decametric. A circular mask was applied to satellite images to match the field of view of sky cameras and not bias the model towards particular angular directions around the camera. The training-validation set was composed of 432 pairs of satellite and sky images collected from June 2022 to December 2023, spanning all seasons, and the test set comprised 145 samples acquired from January to December 2024, a full calendar year (\ref{section:data}). Classifying each test scene from its cloud mask, obtained with the Spectral ENcoder for SEnsor Independence version 2 (SEnSeI-v2) model (Sect.~\ref{sec:methods}), (frame pixels excluded) as \emph{multilayer} when thin and thick cloud each cover at least \SI{10}{\percent} of the scene, and otherwise as \emph{clear} (total thin + thick cloud fraction $<\SI{10}{\percent}$), \emph{overcast} ($\geq \SI{90}{\percent}$) or \emph{partly cloudy} (in between), the test set comprises 18 clear (\SI{12.4}{\percent}), 39 partly cloudy (\SI{26.9}{\percent}), 74 overcast (\SI{51.0}{\percent}) and 14 multilayer (\SI{9.7}{\percent}) scenes. To ensure a robust analysis of the model performance and characteristics, 10-fold cross-validation was implemented, with one or two models (independent training runs from different random initialisations) trained per fold depending on the experiment. All hyperparameters, architecture choices and the pseudo-sample ratio (Sect.~\ref{sec:augmentation_results}) were selected using only the 2022--2023 cross-validation results, and the independent 2024 test set was used exactly once, for the final evaluation reported in Sect.~\ref{sec:final_assessment}. Unless stated otherwise, a reported value is the mean across the cross-validated models $\pm$ the standard error of the mean (SEM), and a reported percentage change is the mean of the per-fold relative change with respect to the corresponding full-model fold.

\subsection{Model architecture and training}

Throughout this paper we use \emph{cloud field} for the physical, georeferenced spatial distribution of clouds, \emph{TOA reflectance map} for the continuous regression output $\text{s}_\text{r}$, and \emph{cloud mask} for the four-class segmentation output $\text{s}_\text{m}$.

The proposed algorithm for mapping the local cloud field from sky images is a multi-task encoder--decoder neural network predicting the TOA reflectance observation $\text{s}_\text{r} \in \mathbb{R}^{h \times w \times b}$ acquired by a LEO satellite and the corresponding cloud mask $\text{s}_\text{m} \in \mathbb{R}^{h \times w \times c}$. The ground-truth labels for $\text{s}_\text{m}$ are obtained by applying the sensor-independent SEnSeI-v2 cloud-segmentation model to the Sentinel-2 imagery itself \citep{francisSensorIndependentCloud2024}, distinguishing four classes: thin cloud, thick cloud, cloud shadow and surface. The Ascending model $\mathcal{A}$ described in Eq.~(\ref{equ:ascending_model}), is conditioned on a pair of ground-level views, $\text{c}_1 \in \mathbb{R}^{h \times w \times 3}$ and $\text{c}_2 \in \mathbb{R}^{h \times w \times 3}$, taken by two cameras aligned North--South and located approximately \SI{600}{\metre} from each other. To facilitate the cloud field mapping task, both sky images were first unwrapped on a rectangular regular grid via an azimuthal equidistant projection assuming a fixed cloud height $H=2$\,km, representative of the low-to-mid-level cloud that dominates the SIRTA dataset (Sect.~\ref{section:skyimages}), before being flipped along the vertical axis (West--East) to align cloud patterns with the satellite perspective. This projection only serves as a geometric prior: the mapping between the sky-image and satellite perspectives is learned by the network directly from the paired training data, so that the model can adapt to any cloud height, including multi-layer and high-cloud scenes (Sect.~\ref{sec:final_assessment}). Auxiliary predictors include the viewing zenith $\theta_{\text{va}}$ and azimuthal $\phi_{\text{va}}$ angles for the satellite observations as well as the sensing times of the cameras, $t_{\text{c}_1}$ and $t_{\text{c}_2}$, relative to the satellite acquisition time $t_{\text{s}}$.

\begin{equation}
    \{\text{s}_\text{r}, \text{s}_\text{m}\} = \mathcal{A}(\text{c}_1, \text{c}_2, \theta_{\text{va}}, \phi_{\text{va}}, t_{\text{s}}-t_{\text{c}_1}, t_{\text{s}}-t_{\text{c}_2})
    \label{equ:ascending_model}
\end{equation}

The total training loss is $L = \lambda_{\text{ref}} L_{\text{ref}} + \lambda_{\text{mask}} L_{\text{mask}}$, where $L_{\text{ref}}$ is a pixelwise $L_1$ loss on the TOA reflectance prediction $\text{s}_\text{r}$, $L_{\text{mask}}$ is a pixelwise cross-entropy loss on the four-class segmentation logits $\text{s}_\text{m}$, and the weights depend on the task the model is optimised for: a reflectance-focused set-up ($\lambda_{\text{ref}}=1$, $\lambda_{\text{mask}}=0.001$), under which all reported TOA reflectance metrics are obtained, and a segmentation-focused set-up ($\lambda_{\text{ref}}=0.1$, $\lambda_{\text{mask}}=1$), under which the segmentation loss dominates and all reported cloud-mask metrics are obtained. These weights were tuned as hyperparameters by grid search on the cross-validation folds, so that the secondary task acts as a regulariser that improves performance on the focused task rather than competing with it. The rationale for selecting the $L_1$ metric for training, over perceptual quality metrics such as the learned perceptual image patch similarity \citep{zhangUnreasonableEffectivenessDeep2018}, is to prioritise image fidelity over perceptual realism.

Predicting two modalities serves multiple objectives. First, both signals describe different aspects of the cloud field which can be leveraged to retrieve surface solar irradiance \citep{vanNeerbos2026HeLEOsat}: the cloud mask locates clouds and cloud shadows in the LEO observation, whereas the TOA reflectance map characterises the optical properties of clouds, including their thickness and composition, and can be used to derive a cloud index for irradiance retrieval. Second, the joint prediction of both modalities using a single model helps regularise the neural network through the weighted reflectance and masking loss terms---$L_{\text{ref}}$ and $L_{\text{mask}}$---driving the learning (Fig.~\ref{fig:bluemirror}C).

\subsection{Data augmentation via self-training}
\label{sec:augmentation_method}

One of the limitations of this approach is the rare occurrence of satellite flyovers resulting in a limited number of training samples. For example, the pair of identical Sentinel-2 satellites has a revisit time of \SI{5}{\day} at the equator, hence fewer than 100 observations per year. However, the intersection of cloud observations from a given satellite and a ground-level camera system represents a fraction of their union: Sentinel-2 covers all terrestrial and coastal areas between latitudes \SI{56}{\degree}\,S and \SI{82}{\degree}\,N every few days, while sky cameras typically capture cloud dynamics at a second to minute resolution.

To leverage this considerable set of unpaired data, we used a semi-supervised learning method framed as self-training: a model was initially trained on all available labelled data (i.e. true pairs of satellite and sky camera images), and subsequently applied to unlabelled observations to generate pseudo-labels, effectively augmenting the training set for building an improved model. The resulting algorithm typically achieves better performances than the original model owing to the higher diversity of the enhanced training set.

In the context of BlueMirror, both sky images and satellite observations are unpaired. Therefore, in addition to Ascending model $\mathcal{A}$ used to produce pseudo-satellite observations ($\widehat{\text{s}_\text{r}}$, $\widehat{\text{s}_\text{m}}$) from images taken by the cameras, Descending model $\mathcal{D}$ was trained to replicate the inverse mapping, i.e. generate sky-camera views of the cloud field, $\widehat{\text{c}_1} \in \mathbb{R}^{h \times w}$ and $\widehat{\text{c}_2} \in \mathbb{R}^{h \times w}$, from actual satellite observations and concomitant zenith $\theta_{\text{sa}}$ and azimuthal $\phi_{\text{sa}}$ solar angles (Eq.~\ref{equ:descending_model}).

\begin{equation}
    \{\widehat{\text{c}_1}, \widehat{\text{c}_2}\} = \mathcal{D}(\text{s}_\text{r}, \theta_{\text{sa}}, \phi_{\text{sa}})
    \label{equ:descending_model}
\end{equation}

The two models, i.e. $\mathcal{A}$ and $\mathcal{D}$, have a similar architecture based on ResNet-18-style encoders spatially downscaling the input from $128\times128$ to $16\times16$ with 256 channels (Fig.~\ref{fig:bluemirror}B). The Ascending model uses two independent encoders (one per camera view), whose feature maps are concatenated along the channel dimension, whereas the Descending model uses a single encoder. The features are fed into two decoders that progressively increase the spatial dimensions back to $128\times128$ by alternating bilinear upsampling layers and ResNet modules, producing the reflectance and segmentation outputs, respectively. The Ascending model contains approximately 11M parameters while the Descending model has about 7M parameters. Inputs are normalised using training-set statistics, and neither class weighting nor data augmentation (beyond the self-training procedure described below) is used. The learning rates were $5 \times 10^{-4}$ and $2 \times 10^{-3}$, respectively, the lower rate being required for stable convergence of the Ascending model, which solves a harder, underdetermined mapping from two partial ground views. The optimiser was Adam with a constant learning rate, batch size 8, and early stopping with a patience of 200~epochs on the validation loss.

\begin{figure*}[htbp]
\centering
\includegraphics[width=\textwidth]{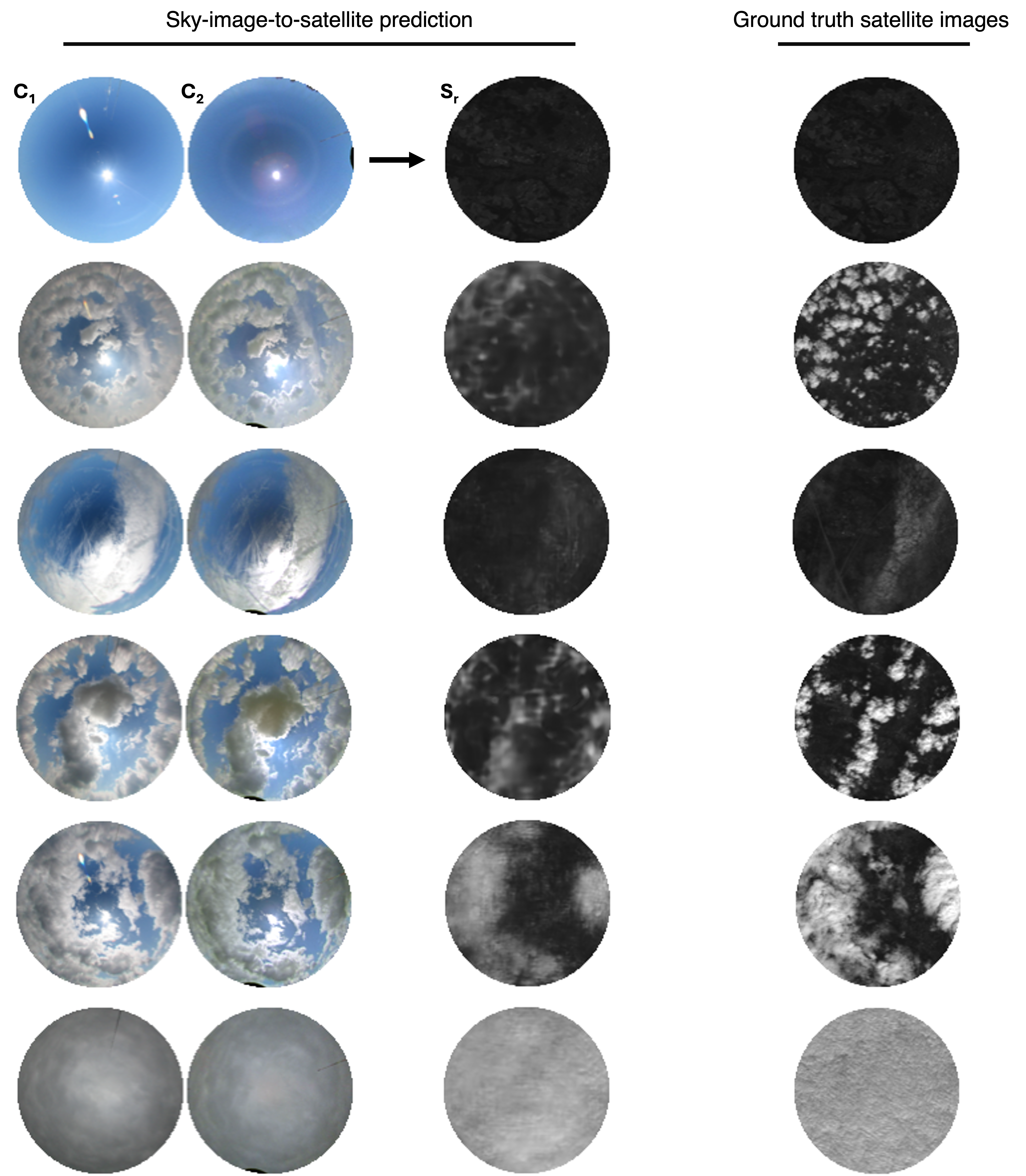}
\caption{Synthetic satellite views are generated by a preliminary Ascending model to augment the training set using unlabelled sky images. Despite some fuzziness due to the deterministic aspect of the prediction, the model outputs highlight the possibility to learn a mapping from ground-level to satellite views. Once trained, this preliminary transfer function was applied to label 10\,000 unpaired sky images from days without satellite overpass.}
\label{fig:cam2sat_examples}
\end{figure*}

The two preliminary models were used to label two sets of 10\,000 samples each. The first set includes sky images collected from 07:00 to 20:00\,UTC between June 2022 and December 2023. These additional training samples offer a wider variety of sky conditions and solar angles. To avoid information leak, only days which have not been visited by Sentinel-2 are considered. These sky image pairs are then labelled by the camera-to-satellite model trained on the initial dataset comprising real sky and satellite matches only. Some examples of this transfer under different cloud conditions are shown in Fig.~\ref{fig:cam2sat_examples}. Model outputs show coherent satellite views that resemble the ones of actual satellite observations despite a difficulty to predict the level of reflectance over cloudy areas.

\begin{figure*}[htbp]
\centering
\includegraphics[width=\textwidth]{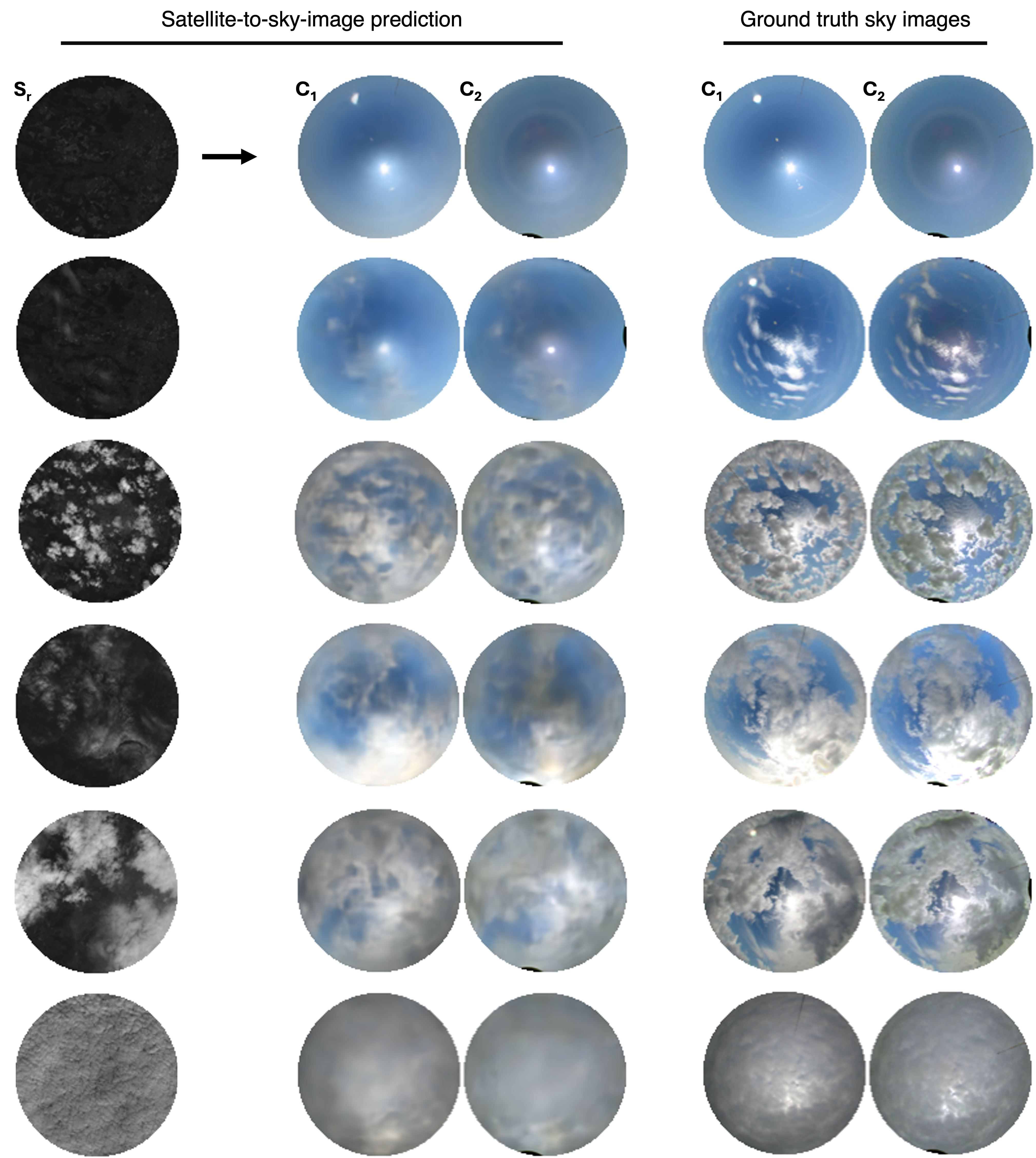}
\caption{Pseudo-sky images derived from unpaired satellite views are generated to create additional training samples. Similarly to Fig.~\ref{fig:cam2sat_examples}, the cloud patterns predicted by the model are realistic with some blurriness due to the deterministic nature of the model. 10\,000 sky images were derived following this approach to form additional samples.}
\label{fig:sat2cam_examples}
\end{figure*}

The second set of synthetic training samples is composed of satellite views collected over a large part of France (latitude in [43.844, 49.021]; longitude in [$-0.738$, 5.372]) from 2019 to 2023 and corresponding pseudo-sky images predicted by a satellite-to-camera inverse model. Sentinel-2 tiles overlapping with SIRTA's atmospheric station are not included in this dataset to avoid information leakage (Fig.~\ref{fig:bluemirror}B). In both cases, the blurriness of the predictions is caused by the deterministic nature of the modelling approach which averages out diverse possible outputs based on the limited information available in the input data. Still, the model is able to capture structured cloud patterns as well as the approximate sun location in the image (Fig.~\ref{fig:sat2cam_examples}).

Beside augmenting the data with more varied cloud patterns, this technique increases the diversity of solar and satellite viewing angles which are constrained by the orbital characteristics of the satellite in the original dataset. In this study, two orbits cover the location of the SIRTA observatory around 11:00\,UTC with azimuthal satellite viewing angles of \SI{115}{\degree} and \SI{295}{\degree}. The zenithal viewing angle ranges from 6.9 to \SI{7.9}{\degree}.

The balance between actual and synthetic training samples used to fit the final Ascending model was selected via a parameter sweep over the proportion of pseudo-samples in the training set, and the corresponding sensitivity analysis is reported in Sect.~\ref{sec:augmentation_results}.

\section{Results}
\label{sec:results}

The experiments described below follow the three questions raised in the Introduction: which inputs and preprocessing choices the sky-to-satellite mapping depends on (Sect.~\ref{sec:ablation_results}), whether the scarcity of paired training data can be overcome through self-training (Sect.~\ref{sec:augmentation_results}), and how well -- and over what spatial extent -- the resulting model performs on an independent test set (Sect.~\ref{sec:final_assessment}).

For a scene with reference and predicted TOA reflectance $y_i$ and $\hat{y}_i$ over $N$ valid (unmasked) pixels, the mean absolute error is $\text{MAE} = \frac{1}{N}\sum_{i=1}^{N} |y_i - \hat{y}_i|$ and $\text{bias} = \frac{1}{N}\sum_{i=1}^{N} (y_i - \hat{y}_i)$. For the final model (Sect.~\ref{sec:final_assessment}), predictions are first averaged over the cross-validated models into an ensemble prediction, and the MAE, bias and correlation are computed over all valid pixels of the 145 test scenes pooled together (equivalently, the per-scene MAE averaged over scenes, since every scene has the same number of valid pixels). The density plot, histograms and residual distribution of Fig.~\ref{fig:error_histogram} and the error map of Fig.~\ref{fig:radial_mae}A are derived from the same ensemble prediction. The cloud-mask metrics of Sect.~\ref{sec:final_assessment} are computed from the pixel-wise confusion matrix pooled over the individual predictions of the cross-validated models and all test scenes. Elsewhere (Tables~\ref{tab:ablation} and~\ref{tab:baselines}, Fig.~\ref{fig:val_reflectance_vs_perc_sim_images}), metrics are computed for each model separately and reported as the mean $\pm$ SEM across models (Sect.~\ref{sec:methods}).

\subsection{Key factors influencing the learning of a mapping between sky and satellite images}
\label{sec:ablation_results}

Prior to augmenting the final training set with pseudo-sky and satellite images, an ablation study was conducted to estimate the importance of each input modality for both the Ascending and Descending models. Regarding the latter model that predicts the sky image from the top view, the sun angles contribute substantially to the overall performance: conditioning on the sun angle decreases the validation MAE from $0.0731 \pm 0.0013$ to $0.0651 \pm 0.0010$ ($\SI{-10.8 \pm 1.2}{\percent}$, mean over folds $\pm$ SEM, Table~\ref{tab:ablation}), with a lower MAE in every one of the 10 folds. This can be explained by the importance of correctly predicting the sun location in the sky images and the difficulty of inferring its angular position from a satellite image only. Figure~\ref{fig:viewing_azimuth_vs_zenith_angles}B depicts the trajectory of the sun in the test set.

\begin{table}[t]
	\centering
	\small
	\caption{Input ablation for the Ascending (camera-to-satellite) and Descending (satellite-to-camera) models. Ascending model: MAE on the TOA reflectance. Descending model: trained without pseudo-samples, MAE on the de-normalised sky-image pixel values ($[0,1]$), pooled over both camera views. All MAE values are on the validation folds. Values are the mean over folds $\pm$ the SEM. $\Delta$ is the per-fold relative change with respect to the full model, $100\,(\mathrm{MAE}_{\text{full}}-\mathrm{MAE}_{\text{cond}})/\mathrm{MAE}_{\text{cond}}$, averaged over the folds.}
	\label{tab:ablation}
	\begin{tabular}{lcc}
		\hline\hline
		Input removed & MAE ($\times10^{-2}$) & $\Delta$ vs.\ full model (\%) \\
		\hline
		\multicolumn{3}{l}{\textit{Ascending model}} \\
		-- (full model)          & $5.94 \pm 0.32$ & --            \\
		Cloud-field projection   & $6.14 \pm 0.33$ & $-3.2 \pm 0.9$ \\
		Sky camera $\text{c}_1$  & $5.97 \pm 0.30$ & $-0.6 \pm 1.0$ \\
		Sky camera $\text{c}_2$  & $6.16 \pm 0.35$ & $-3.5 \pm 0.8$ \\
		Satellite viewing angles & $6.00 \pm 0.32$ & $-1.2 \pm 0.7$ \\
		Relative sensing time    & $5.94 \pm 0.32$ & $-0.1 \pm 0.4$ \\
		\hline
		\multicolumn{3}{l}{\textit{Descending model}} \\
		-- (full model)          & $6.51 \pm 0.10$ & --            \\
		Sun angle                & $7.31 \pm 0.13$ & $-10.8 \pm 1.2$ \\
		\hline\hline
	\end{tabular}
\end{table}

In the case of the Ascending model, projecting the cloud field onto a horizontal plane as a preprocessing step to increase the visual similarity between sky and satellite views (see \ref{section:skyimages}) decreased the MAE of the predicted TOA reflectance by $\SI{3.2 \pm 0.9}{\percent}$ on the validation set (Table~\ref{tab:ablation}). The ablation also revealed a clear asymmetry between the contributions of the two sky cameras: removing camera $\text{c}_2$ degraded the MAE by $\SI{3.5 \pm 0.8}{\percent}$, whereas removing camera $\text{c}_1$ had limited resolvable effect ($\SI{-0.6 \pm 1.0}{\percent}$). This asymmetry is consistent with differences in sensor and hardware quality, the $\text{c}_1$ camera having been installed in 2015 against 2022 for $\text{c}_2$. Providing the relative sensing time to the model produced no measurable change on its own ($\SI{-0.1 \pm 0.4}{\percent}$). Its effect became appreciable only once the maximum temporal difference allowed between sky and satellite observations was relaxed from $30\,\text{s}$ to $1\,\text{min}$ for $\text{c}_1$. This more relaxed capture interval was adopted for the rest of the study to avoid discarding temporally misaligned satellite images given the limited temporal resolution of the $\text{c}_1$ camera (\SI{2}{\minute}) and was not required for $\text{c}_2$, whose acquisition frequency is \SI{30}{\second}. Conditioning the model on the satellite viewing angles --- which govern where clouds appear in the satellite image --- improved the MAE by $\SI{1.2 \pm 0.7}{\percent}$. Overall, learning a mapping between top and bottom views was facilitated by correcting the distortion of the sky images and by supplying informative predictors such as the temporal mismatch between observations and the solar and satellite viewing angles, with the cloud-field projection and the second sky camera providing the clearest gains.

To assess the contribution of the BlueMirror architecture itself, independently of the geometric preprocessing and self-training strategy evaluated above and in Sect.~\ref{sec:augmentation_results}, we additionally compared it against standard image-to-image translation baselines (a U-Net and a SegFormer-based architecture \citep{xieSegFormerSimpleEfficient2021a}) trained on the same inputs, preprocessing, and cross-validation folds. All three architectures share the same input/output definition, hyperparameters and training procedure (loss weighting, optimiser, early stopping, cross-validation folds), and are trained both on the real pairs only and with pseudo-samples (Sect.~\ref{sec:augmentation_method}). Following the loss weighting described in Sect.~\ref{sec:methods}, reflectance metrics are reported for the reflectance-focused models (Table~\ref{tab:baselines}) and per-class cloud-mask metrics for the segmentation-focused models (Table~\ref{tab:per_class}), all evaluated on the 2024 test set. BlueMirror achieves the lowest MAE and root mean square error (RMSE) and the highest correlation in both settings. Its advantage is largest without pseudo-samples (MAE $0.0997 \pm 0.0007$ against $0.1087 \pm 0.0012$ for U-Net and $0.1111 \pm 0.0011$ for SegFormer), consistent with a compact architecture being better suited to the small paired training set, while pseudo-samples substantially reduce the MAE of U-Net and SegFormer (marginally that of BlueMirror), narrowing the gap between architectures. For the cloud mask (Table~\ref{tab:per_class}), BlueMirror reaches the highest Intersection-over-Union (IoU) for surface, thick cloud and cloud shadow, and U-Net for thin cloud.

\begin{table*}[t]
	\centering
	\small
	\caption{Comparison of BlueMirror with standard image-to-image translation baselines trained under identical conditions, evaluated on the 2024 test set (145 scenes). Values are the mean over the cross-validated models $\pm$ the SEM. MAE, RMSE, bias and correlation ($r$) refer to the TOA reflectance predicted by the reflectance-focused models ($\lambda_{\text{ref}}=1$, $\lambda_{\text{mask}}=0.001$). Per-class cloud-mask results of the segmentation-focused models are given in Table~\ref{tab:per_class}. Bias is reference $-$ predicted, as in Sect.~\ref{sec:results}. Best value per column and setting in bold.}
	\label{tab:baselines}
\resizebox{\textwidth}{!}{\begin{tabular}{llccccc}
		\hline\hline
		Training data & Model & MAE & RMSE & Bias & $r$ \\
		\hline
		Real pairs only & BlueMirror & $\mathbf{0.0997 \pm 0.0007}$ & $\mathbf{0.1467 \pm 0.0009}$ & $+0.0364 \pm 0.0016$ & $\mathbf{0.831 \pm 0.002}$ \\
		                & U-Net      & $0.1087 \pm 0.0012$ & $0.1588 \pm 0.0020$ & $+0.0441 \pm 0.0024$ & $0.802 \pm 0.005$ \\
		                & SegFormer  & $0.1111 \pm 0.0011$ & $0.1582 \pm 0.0015$ & $\mathbf{+0.0348 \pm 0.0018}$ & $0.797 \pm 0.004$ \\
		\hline
		With pseudo-samples & BlueMirror & $\mathbf{0.0989 \pm 0.0009}$ & $\mathbf{0.1459 \pm 0.0014}$ & $\mathbf{+0.0359 \pm 0.0024}$ & $\mathbf{0.833 \pm 0.003}$ \\
		                    & U-Net      & $0.1019 \pm 0.0011$ & $0.1502 \pm 0.0016$ & $+0.0399 \pm 0.0030$ & $0.825 \pm 0.004$ \\
		                    & SegFormer  & $0.1015 \pm 0.0013$ & $0.1478 \pm 0.0017$ & $+0.0384 \pm 0.0027$ & $0.830 \pm 0.003$ \\
		\hline\hline
	\end{tabular}}
\end{table*}

\begin{table}[t]
	\centering
	\small
	\caption{Per-class performance of the cloud mask on the 2024 test set (segmentation-focused cross-validated models, frame pixels excluded). IoU and F1 score are computed from the pixel-wise confusion matrix pooled over all models and test scenes (Fig.~\ref{fig:error_histogram}D for BlueMirror).}
	\label{tab:per_class}
	\begin{tabular}{lcccccc}
		\hline\hline
		 & \multicolumn{2}{c}{BlueMirror} & \multicolumn{2}{c}{U-Net} & \multicolumn{2}{c}{SegFormer} \\
		Class & IoU & F1 & IoU & F1 & IoU & F1 \\
		\hline
		Surface      & $\mathbf{0.631}$ & $\mathbf{0.774}$ & $0.617$ & $0.763$ & $0.619$ & $0.765$ \\
		Thin cloud   & $0.313$ & $0.477$ & $\mathbf{0.338}$ & $\mathbf{0.505}$ & $0.263$ & $0.417$ \\
		Thick cloud  & $\mathbf{0.828}$ & $\mathbf{0.906}$ & $0.825$ & $0.904$ & $0.820$ & $0.901$ \\
		Cloud shadow & $\mathbf{0.111}$ & $\mathbf{0.200}$ & $0.083$ & $0.152$ & $0.065$ & $0.122$ \\
		\hline\hline
	\end{tabular}
\end{table}

\subsection{Effect of training data augmentation on model performance}
\label{sec:augmentation_results}

\begin{figure*}[htbp]
\centering
\makebox[\textwidth][c]{\includegraphics[width=1.15\textwidth]{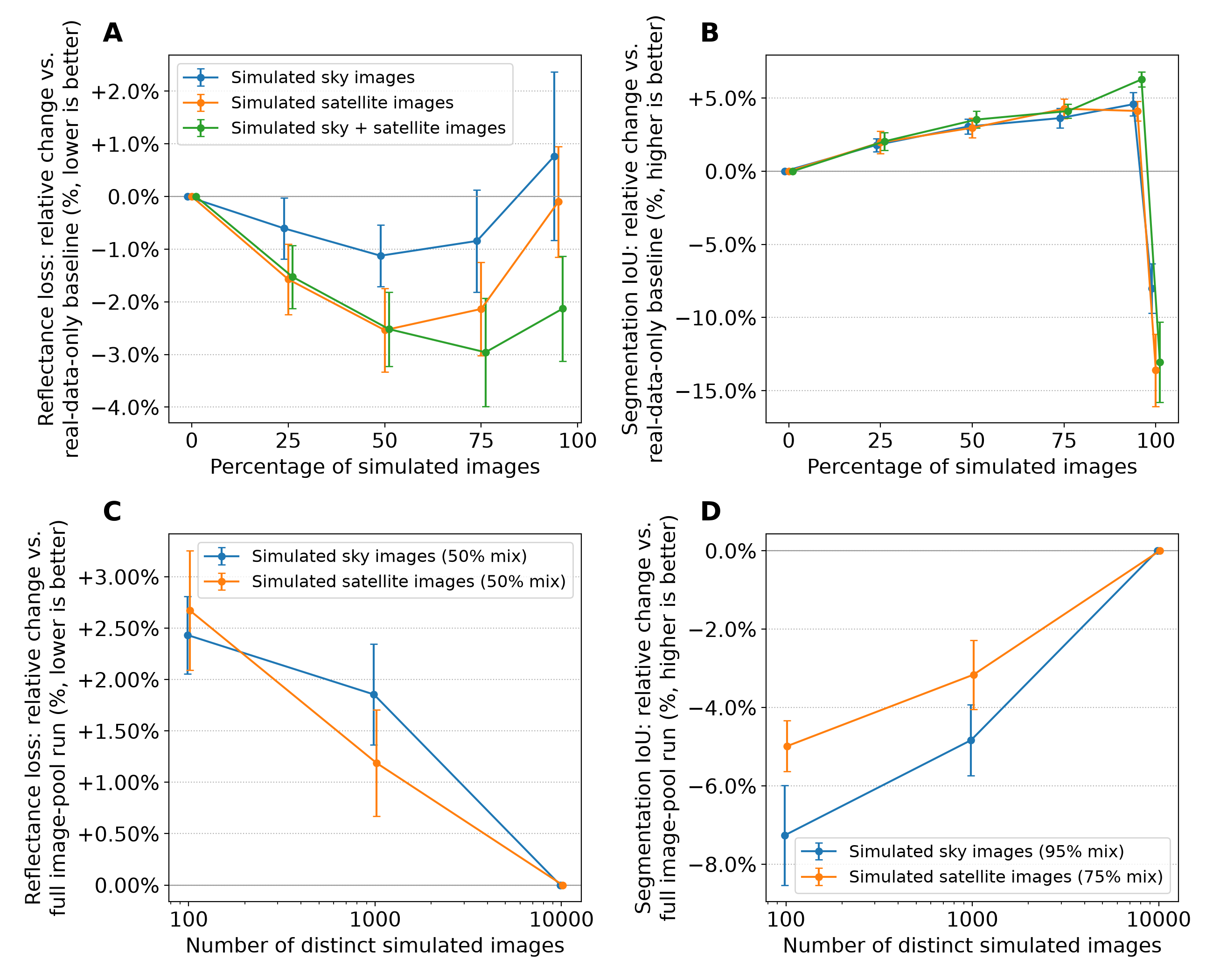}}
\caption{The models achieve higher performances when the training set includes a large proportion of diverse synthetic observations. Percentage values on the $y$-axis denote the per-fold relative change in validation MAE (panels A, C) or IoU (panels B, D) with respect to the base model trained on the 432 real pairs only (panels A, B; baseline: IoU $=0.434$, MAE $=0.0604$) or to the model trained with the full pool of 10\,000 pseudo-images (panels C, D). Negative values denote an improvement in MAE, positive values an improvement in IoU. Error bars show the SEM across the cross-validation folds. (A) Sensitivity of the reflectance loss to the percentage of simulated sky and satellite images in the training set. (B) Sensitivity of the Intersection-over-Union (IoU) metric to the proportion of pseudo-sky and satellite samples in the training set. The abrupt change at $\SI{100}{\percent}$ synthetic data corresponds to the complete absence of real training pairs (see main text). (C) Increasing the number of pseudo-images in the training set leads to more accurate predictions of reflectance map. (D) The IoU score of the model exhibits a log-linear relationship with the number of distinct pseudo-images used for model training.
}
\label{fig:val_reflectance_vs_perc_sim_images}
\end{figure*}

Following the ablation study that directed our modelling strategy, the self-training procedure described in Sect.~\ref{sec:augmentation_method} was applied to extend the initial 432 paired training samples with synthetic sky and satellite views (Figs.~\ref{fig:cam2sat_examples} and~\ref{fig:sat2cam_examples}). Relative to the base model trained on the 432 real pairs only (baseline: frame-excluded IoU $=0.434$, MAE $=0.0604$), the optimal performance was observed for a percentage of simulated samples ranging from 50 to \SI{90}{\percent} depending on the task and modality. More specifically, the lowest MAE for the TOA reflectance prediction was obtained with a training set composed with \SI{75}{\percent} of simulated sky and satellite views, a $\SI{3}{\percent}$ reduction relative to the baseline (Fig.~\ref{fig:val_reflectance_vs_perc_sim_images}A). For the segmentation task, the IoU metric, which reflects the quality of the predicted masks, increased by $\SI{6.3 \pm 0.5}{\percent}$ up to 0.46 when the training set is composed of \SI{95}{\percent} of pseudo sky and satellite samples (Fig.~\ref{fig:val_reflectance_vs_perc_sim_images}B). Performance degrades abruptly at exactly $\SI{100}{\percent}$ synthetic data, where no real pairs remain in the training set. This single point indicates a global optimum that retains a small fraction of real pairs rather than a monotonic benefit of adding ever more pseudo-samples. In addition, Fig.~\ref{fig:val_reflectance_vs_perc_sim_images}C and~\ref{fig:val_reflectance_vs_perc_sim_images}D show that the diversity of simulated samples contributes to the performance on both tasks, which improved logarithmically with the number of the simulated samples. Altogether, the limited data availability for this modelling exercise can be alleviated via data augmentation using a semi-supervised learning approach called self-training.

Because the pseudo-labels are generated by a model trained on only 432 real pairs, their errors could propagate to, and be amplified by, the self-trained model. We tested this directly by corrupting the simulated satellite targets (the pseudo-labels of the camera-to-satellite pseudo-samples) at a fixed pseudo-sample fraction (\SI{37.5}{\percent} simulated satellite and \SI{37.5}{\percent} simulated sky images, i.e.\ the \SI{75}{\percent} optimum of Fig.~\ref{fig:val_reflectance_vs_perc_sim_images}A), leaving the real pairs, the simulated sky images (whose targets are real Sentinel-2 observations) and the validation and test sets untouched. Two types of spatially correlated noise were applied jointly at three levels: an additive Gaussian reflectance field drawn on an $8\times8$ grid and bilinearly upsampled (structures of about \SI{2.5}{\kilo\metre}), with standard deviation $\sigma$ in units of the reflectance standard deviation (0.23), and the relabelling of each $8\times8$-pixel block (\SI{1.25}{\kilo\metre}) of the cloud mask to a different class with probability $p$. The corruption is fixed for each pseudo-sample, so that it acts as a systematic label error rather than noise averaged out over training epochs. BlueMirror was retrained at each noise level with both loss weightings, with one model per cross-validation fold. Across the three levels, the validation MAE changed by at most \SI{0.3}{\percent} relative to clean pseudo-labels (paired by fold) and the validation IoU by at most \SI{1.6}{\percent}, even at the strongest level ($\sigma=1.0$, i.e.\ 0.23 in reflectance, more than twice the test MAE of the final model, with half of the mask blocks relabelled). The test MAE and IoU changed by at most \SI{1.2}{\percent} and \SI{0.8}{\percent}, respectively, within the fold-to-fold variability (Table~\ref{tab:noise}). These changes are small compared with the benefit of the pseudo-samples themselves: training without them increases the validation MAE by \SI{3.6}{\percent} and decreases the validation IoU by \SI{4.7}{\percent}, so that at every noise level the model still outperforms its counterpart trained without pseudo-samples on the validation metrics and the test IoU. Self-training is therefore robust to pseudo-label errors substantially larger than those of the model generating them, which makes a strong amplification of such errors unlikely.

\begin{table}[t]
	\centering
	\small
	\caption{Robustness of BlueMirror self-training to pseudo-label noise, at a fixed pseudo-sample fraction of \SI{75}{\percent}, compared with training without pseudo-samples. Values are the mean $\pm$ SEM across the cross-validation folds. Noise level 1: $\sigma=0.25$, $p=0.10$; level 2: $\sigma=0.5$, $p=0.25$; level 3: $\sigma=1.0$, $p=0.50$, where $\sigma$ is the standard deviation of the additive reflectance field (in units of the reflectance standard deviation, 0.23) and $p$ the probability of relabelling each $8\times8$-pixel block of the cloud mask. MAE is the TOA reflectance error of the reflectance-focused models, and IoU is the four-class (frame-excluded) mean IoU of the segmentation-focused models, derived from the five-class training metric for the validation set as in Fig.~\ref{fig:val_reflectance_vs_perc_sim_images}.}
	\label{tab:noise}
\resizebox{\columnwidth}{!}{\begin{tabular}{lcccc}
		\hline\hline
		Pseudo-labels & Val.\ MAE & Val.\ IoU & Test MAE & Test IoU \\
		\hline
		None (real pairs only) & $0.0611 \pm 0.0021$ & $0.433 \pm 0.012$ & $0.0990 \pm 0.0008$ & $0.463 \pm 0.004$ \\
		Clean & $0.0591 \pm 0.0023$ & $0.455 \pm 0.012$ & $0.0990 \pm 0.0013$ & $0.476 \pm 0.004$ \\
		Noise level 1 & $0.0593 \pm 0.0022$ & $0.455 \pm 0.013$ & $0.0999 \pm 0.0014$ & $0.478 \pm 0.004$ \\
		Noise level 2 & $0.0592 \pm 0.0023$ & $0.453 \pm 0.013$ & $0.0989 \pm 0.0009$ & $0.477 \pm 0.003$ \\
		Noise level 3 & $0.0592 \pm 0.0024$ & $0.447 \pm 0.012$ & $0.0977 \pm 0.0006$ & $0.472 \pm 0.003$ \\
		\hline\hline
	\end{tabular}}
\end{table}

\subsection{Qualitative and quantitative assessment of the final model performance}
\label{sec:final_assessment}

\begin{figure*}[htbp]
\centering
\includegraphics[width=\textwidth]{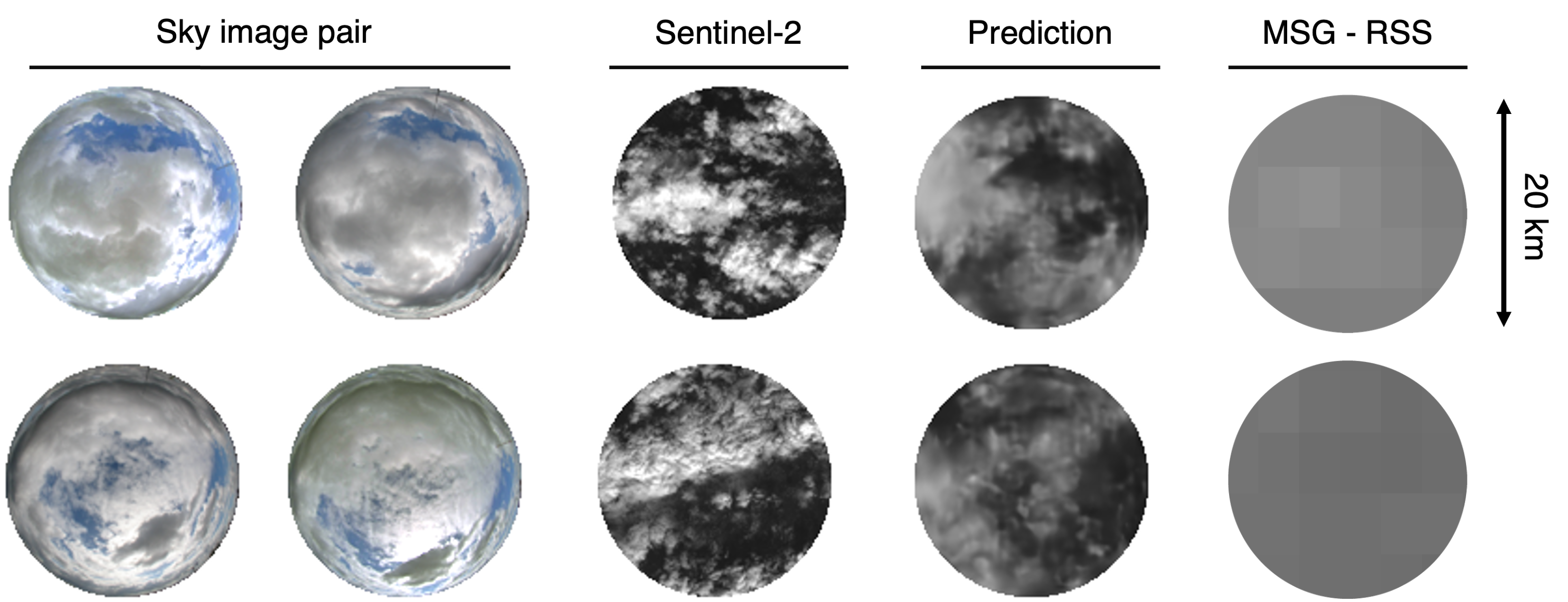}
\caption{Comparison of the cloud field predicted by the model with the ground truth Sentinel-2 image and the concomitant Rapid Scan High Rate Spinning Enhanced Visible and InfraRed Imager (SEVIRI) IR 3.9 observation (MSG). The spatial resolution of the proposed method is significantly improved both spatially and temporally while being location independent contrary to geostationary data. This comparison is illustrative rather than a systematic evaluation: geostationary and LEO-derived cloud imagery differ in viewing geometry and implied parallax correction (Sect.~\ref{sec:discussion}), so a pixel-wise accuracy comparison after regridding would conflate genuine skill differences with this geometric mismatch.}
\label{fig:results_1}
\end{figure*}

Following the insights gained from the data augmentation experiment, the final Ascending model was trained on a set composed of 432 actual pairs as well as 10\,000 pairs with simulated sky images and 10\,000 pairs with simulated satellite images. The prediction skills of the model are illustrated by complex samples from the test set collected in partly cloudy conditions depicted in Fig.~\ref{fig:results_1}. Despite some errors in the spatial distribution of the predicted cloud field due to the difficulty of the task, the overall pattern is coherent. Additionally, the spatial resolution obtained with this method is significantly higher than meteorological observations such as the ones provided by the Rapid Scan Service (RSS) of Meteosat Second Generation (MSG) satellites (about $3\times5$\,km at the location of the camera system) used in short-term solar forecasting \citep{paletta2023omnivision}.

\begin{figure*}[htbp]
\centering
\makebox[\textwidth][c]{\includegraphics[width=1.15\textwidth]{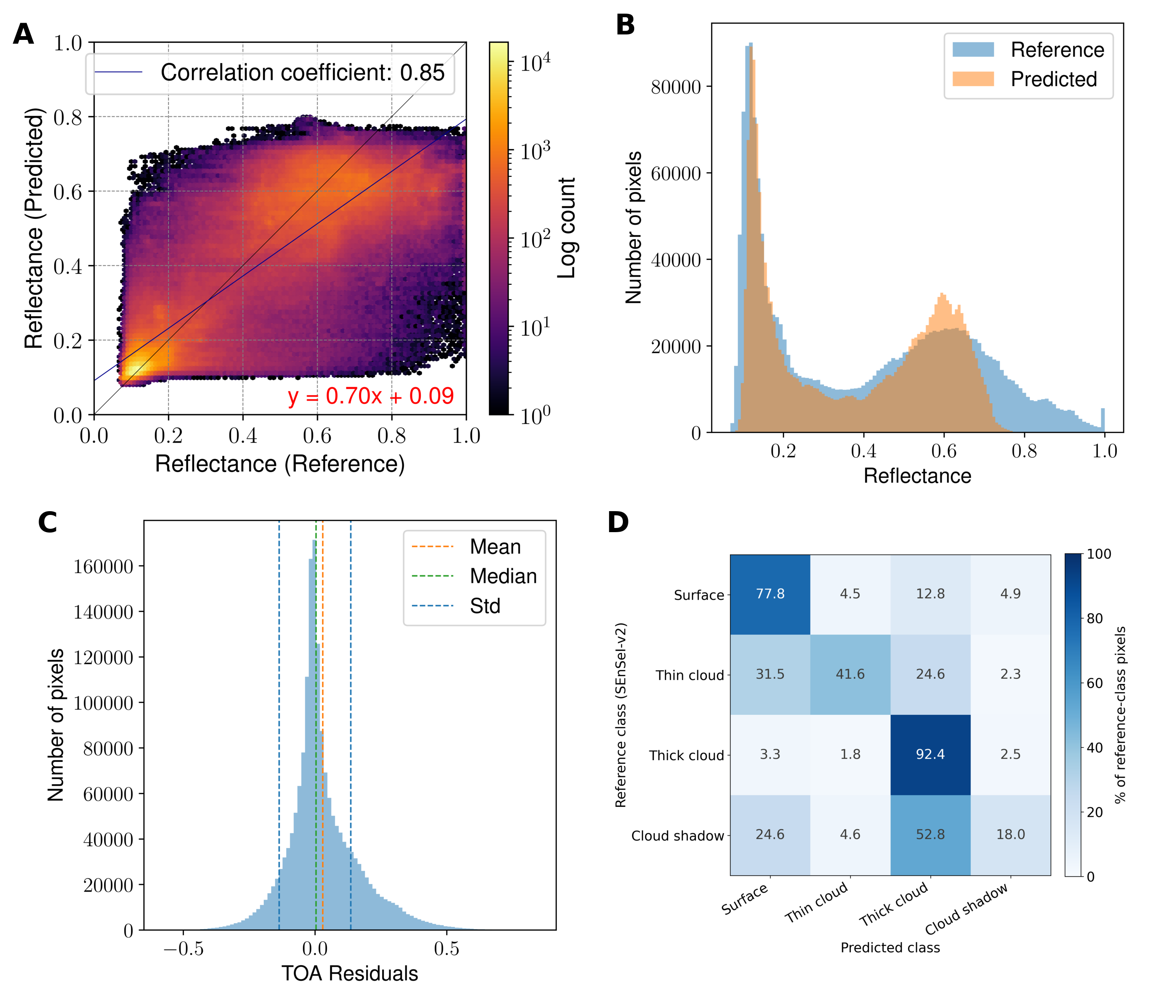}}
\caption{Quantitative results of the satellite view synthesis from all-sky images. (A) Density plot (hexbin/density, logarithmic colour scale, colour = number of pixels per bin) showing the correlation between predicted and reference Top-of-Atmosphere reflectance values, pooled over all test-set pixels of the ensemble prediction of the cross-validated models. (B) The corresponding histograms reveal two modes corresponding to surface and cloud pixels, respectively. Despite the difficulty of predicting the TOA reflectance of clouds from below as shown by a discrepancy in the spread of the right mode, the distributions align closely. (C) Distribution of Sentinel-2 TOA reflectance (B02) residuals (reference $-$ predicted). (D) Confusion matrix of the cloud mask predicted by the segmentation-focused models, pooled over the cross-validated models and all test scenes (frame pixels excluded), normalised by reference class (rows sum to \SI{100}{\percent}).}
\label{fig:error_histogram}
\end{figure*}

The results were evaluated on the test set of 145 pairs of sky and satellite images collected in 2024. To account for the limited size of this test set, the metrics below are given with a \SI{95}{\percent} confidence interval (CI) obtained by bootstrap resampling of the 145 test scenes (\num{10000} resamples, with each scene acquired on a different day), while the spread across the individual cross-validated models is reported separately as a measure of run-to-run variability. For the primary task of synthesising TOA reflectance, we observed a close alignment between predicted and reference values indicated by a correlation coefficient as high as 0.85 for the ensemble prediction of the cross-validated models (Sect.~\ref{sec:results}, \SI{95}{\percent} CI 0.82--0.87), compared with $0.82 \pm 0.01$ for the individual models (mean $\pm$ standard deviation across the models), as illustrated by the 2D density plot in Fig.~\ref{fig:error_histogram}A. In particular, the histogram of predicted values (orange) clearly displays the two modes of the reference distribution (blue) corresponding to cloud-free (left) and cloud (right) pixels (Fig.~\ref{fig:error_histogram}B). As expected, the difference in the spread of the right mode (clouds) demonstrates the difficulty to model the level of radiation reflected by clouds. This can be attributed to the underdetermination of the problem: the cloud reflectance is primarily determined by the 3D distribution of cloud phase and cloud particle size, which is challenging to predict from ground views even if the presence of a cloud is correctly identified.

\begin{figure*}[htbp]
\centering
\makebox[\textwidth][c]{\includegraphics[width=1.15\textwidth]{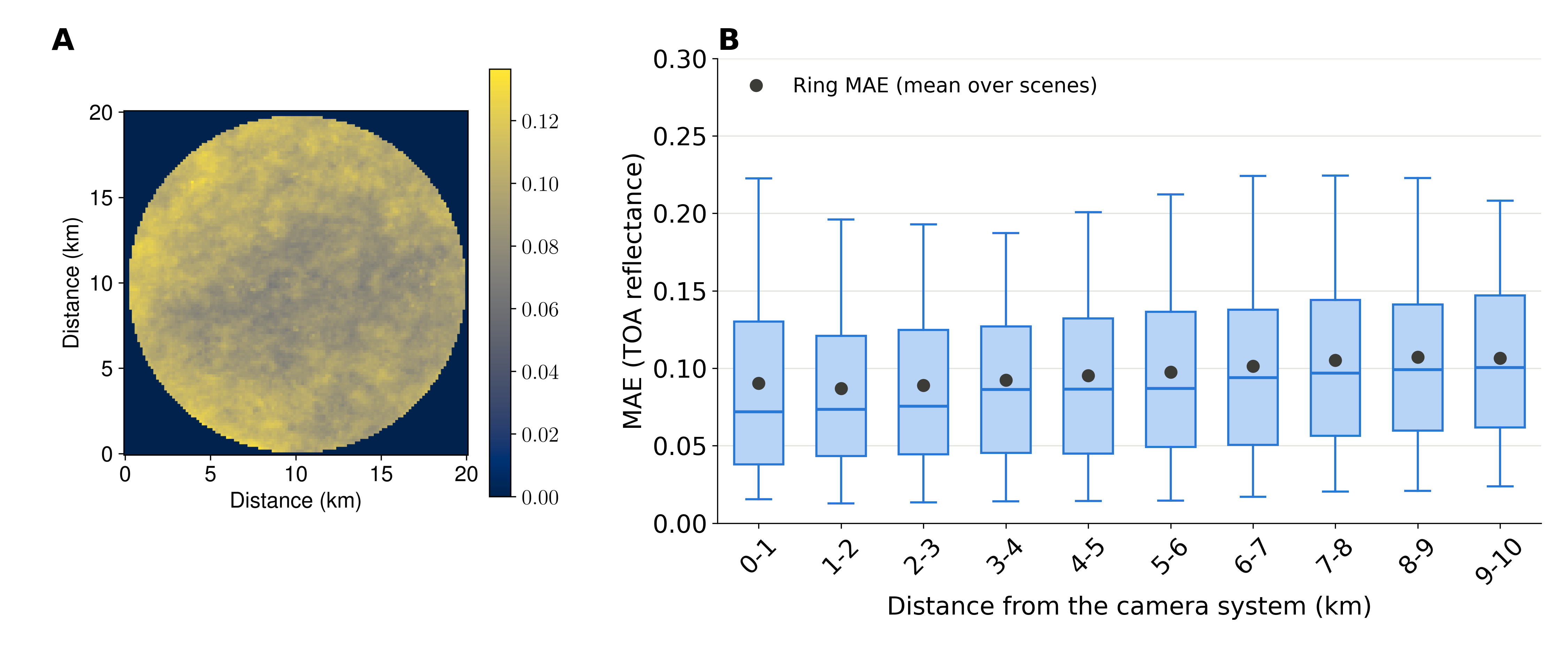}}
\caption{Spatial performance of BlueMirror on the 2024 test set. (A) Residual map based on the per-pixel mean absolute TOA reflectance error of the ensemble prediction, averaged over all 145 test scenes, highlighting a higher accuracy closer to the camera system. (B) TOA reflectance MAE binned by distance from the camera system in \SI{1}{\kilo\metre} rings up to the \SI{10}{\kilo\metre} radius of the satellite tile (ground sampling distance \SI{156.25}{\metre}/pixel). The per-pixel absolute error is averaged over all 145 test scenes and the cross-validated reflectance-focused models, then within each ring (dots). Box plots show the distribution of this ring MAE over the 145 test scenes (median, interquartile range, and 5th--95th percentile whiskers).}
\label{fig:radial_mae}
\end{figure*}

Next, we examined the spatial dimension of the predictive skills. The sky images are projected onto the \SI{20}{\kilo\metre} field of view of the satellite tiles (\ref{section:skyimages}), which corresponds to an elevation cut-off angle of about \SI{10}{\degree} at the projection height. Within this region, the network learns which parts of the sky image are informative for a given point on the satellite footprint directly from the training data, since this mapping depends on the cloud height. The usable spatial coverage is therefore characterised empirically. Averaged over all 145 test scenes, the error increases approximately linearly with distance from the camera system up to \SIrange{8}{9}{\kilo\metre} (Fig.~\ref{fig:radial_mae}). Binning the mean test-set error map in \SI{1}{\kilo\metre} rings quantifies this degradation: the MAE is lowest at \SIrange{1}{2}{\kilo\metre} (0.087) and rises steadily to 0.107 at \SIrange{8}{9}{\kilo\metre}, i.e.\ about \SI{23}{\percent} above its minimum, before levelling off at the edge of the tile (0.106 at \SIrange{9}{10}{\kilo\metre}). This gradual degradation, rather than a sharp cut-off, characterises the spatial extent over which a single BlueMirror camera system supports regional cloud-field reconstruction. The MAE of the TOA predictions in the \SI{10}{\kilo\metre} radius is 0.096 (\SI{95}{\percent} CI 0.086--0.106) with a bias of $+0.029$ (0.016--0.043) (individual models: MAE $0.101 \pm 0.003$, bias $+0.029 \pm 0.009$). The error varies considerably between scenes with the sky conditions: the per-scene MAE has a median of 0.087 and an interquartile range of 0.047--0.130 (5th and 95th percentiles: 0.016 and 0.21). Figure~\ref{fig:error_histogram}C shows an over-representation of large positive residuals in the right tail of the error distribution (i.e. TOA residuals $> 0.4$), indicating a tendency for the model to underestimate the true values in cloudy conditions.

\begin{figure*}[htbp]
\centering
\includegraphics[width=\textwidth]{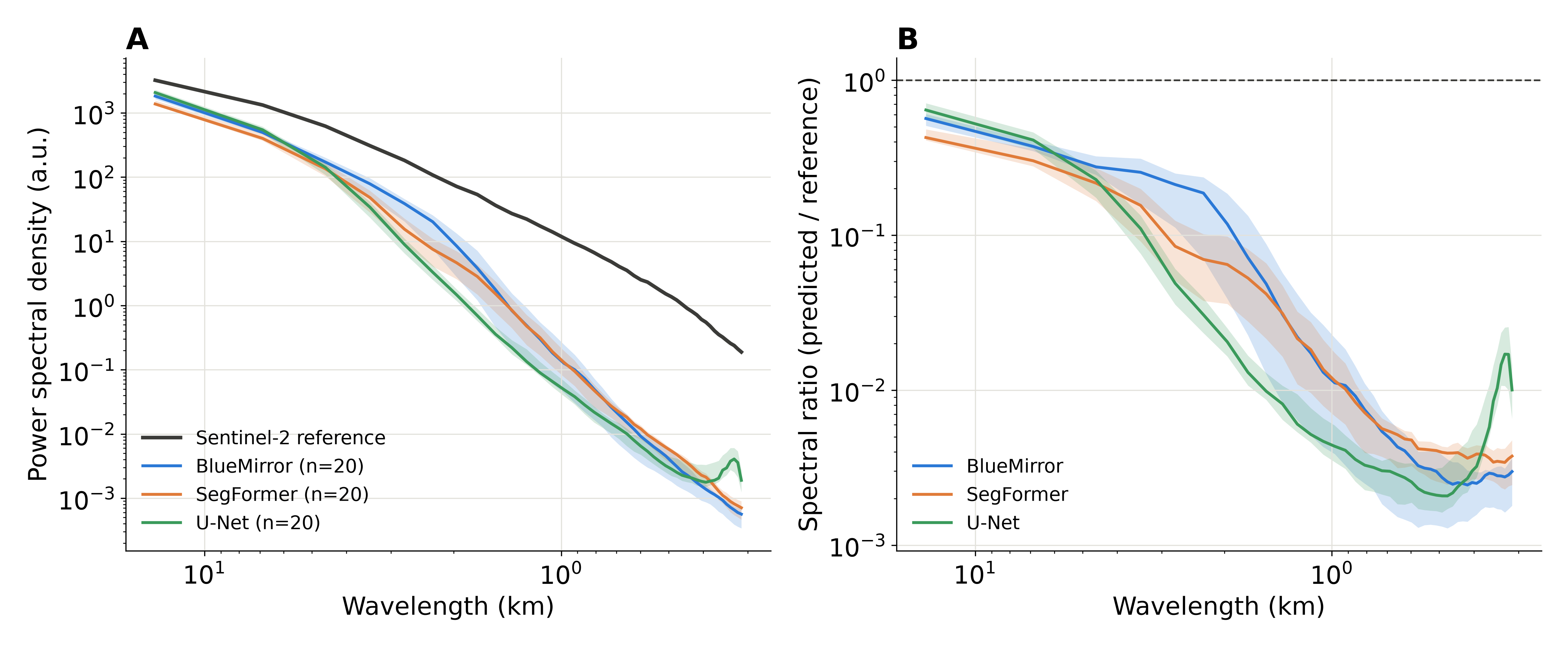}
\caption{Radially averaged spatial power spectrum of TOA reflectance on the 2024 test set (145 scenes, central $13.75\times13.75$\,km crop). (A) Power spectral density of the Sentinel-2 reference and of the predictions of BlueMirror, SegFormer and U-Net (reflectance-focused models trained with pseudo-samples). (B) Ratio of predicted to reference power, with the dashed line marking a perfect match. Lines show the median over the individual cross-validated models of each architecture, shading the interquartile range.}
\label{fig:power_spectrum}
\end{figure*}

Finally, for the cloud masking task, the model reached a global accuracy of \SI{85}{\percent} (\SI{95}{\percent} CI \SIrange{82}{88}{\percent}), an F1 score of \SI{90}{\percent} (\SIrange{87}{92}{\percent}), a precision of \SI{88}{\percent} (\SIrange{85}{91}{\percent}) and a recall of \SI{91}{\percent} (\SIrange{88}{93}{\percent}) for cloud (thin and thick cloud) versus non-cloud pixels. The individual models reached an accuracy of $\SI{85.2 \pm 0.4}{\percent}$, an F1 score of $\SI{89.8 \pm 0.4}{\percent}$, a precision of $\SI{88.5 \pm 1.1}{\percent}$ and a recall of $\SI{91.1 \pm 1.9}{\percent}$ (mean $\pm$ standard deviation across the models). These metrics were derived from approximately 1.3 million cloudy pixels, including both thin and thick clouds, and 0.5 million cloud-free pixels. As these aggregate metrics collapse the four underlying classes (thin cloud, thick cloud, cloud shadow and surface), a per-class breakdown is needed to assess performance on the cloud-shadow class specifically, given its relevance to solar applications. The corresponding confusion matrix is shown in Fig.~\ref{fig:error_histogram}D. Surface (\SI{77.8}{\percent} recall) and thick cloud (\SI{92.4}{\percent}) are well identified, whereas thin cloud is largely mixed with the other classes: only \SI{41.6}{\percent} of thin-cloud pixels are correctly classified, \SI{31.5}{\percent} being predicted as surface and \SI{24.6}{\percent} as thick cloud (Table~\ref{tab:per_class}). Considered as a single cloud class, however, \SI{91.3}{\percent} of cloud pixels are correctly classified. Cloud shadow remains the most difficult class, with \SI{18.0}{\percent} of shadow pixels correctly classified and most of the remainder attributed to cloud (\SI{57.4}{\percent}, of which \SI{52.8}{\percent} thick cloud) or surface (\SI{24.6}{\percent}), consistent with shadows being observed from below only indirectly, through the position of the casting cloud. Across the four classes, \SI{81.6}{\percent} of the pixels are correctly classified. 
Predicted cloud fields are visibly smoother than the Sentinel-2 reference (Fig.~\ref{fig:results_1}). To quantify this smoothing, we computed the radially averaged spatial power spectrum of the predicted and reference TOA reflectance for each of the 145 test scenes. Spectra are computed on the central $88\times88$ pixel crop ($13.75\times13.75$\,km), which lies entirely within the valid disk, after subtracting the scene mean and applying a two-dimensional Hann window, and are averaged over scenes. The analysis covers the three architectures of Table~\ref{tab:baselines} (reflectance-focused, with pseudo-samples), each represented by its individual cross-validated models. Fig.~\ref{fig:power_spectrum} shows that the predictions are damped at all scales, as expected from a pixel-wise conditional estimate, and increasingly so towards short wavelengths. Relative to the reference, BlueMirror retains a median \SI{48}{\percent} of the power at wavelengths above \SI{4}{\kilo\metre}, \SI{23}{\percent} at \SIrange{2}{4}{\kilo\metre}, \SI{6.5}{\percent} at \SIrange{1}{2}{\kilo\metre} and \SI{0.7}{\percent} below \SI{1}{\kilo\metre}, against \SI{37}{\percent}, \SI{12}{\percent}, \SI{4.5}{\percent} and \SI{0.7}{\percent} for SegFormer and \SI{54}{\percent}, \SI{8}{\percent}, \SI{1.3}{\percent} and \SI{0.3}{\percent} for U-Net. Normalising the spectral ratio by its value above \SI{4}{\kilo\metre}, the wavelength below which less than half of the (relative) reference power is retained is \SI{2.8}{\kilo\metre} for BlueMirror, \SI{3.4}{\kilo\metre} for SegFormer and \SI{4.6}{\kilo\metre} for U-Net (medians over the models). The increase of the U-Net ratio close to the Nyquist wavelength (\SI{312.5}{\metre}) reflects high-frequency upsampling artefacts rather than recovered detail. Averaging the cross-validated models into an ensemble prediction further reduces the fine-scale power (e.g.\ \SI{7}{\percent} instead of \SI{23}{\percent} at \SIrange{2}{4}{\kilo\metre} for BlueMirror), since the individual models disagree mostly on the small-scale structure.

Overall, the model displayed good modelling skills over the full \SI{10}{\kilo\metre} radius, with an error increasing approximately linearly with distance up to \SIrange{8}{9}{\kilo\metre}, which could support regional portfolio solar modelling, but penalised by the difficulty to estimate the TOA reflectance level of cloudy pixels.

\section{Discussion}
\label{sec:discussion}

Mapping the complex relationship between ground-based sky images and satellite observations presents a new challenge for advancing high-resolution cloud models essential for modelling distributed solar energy generation. Our study demonstrates that integrating key physical and temporal predictors while augmenting the training set via self-training can significantly enhance model performance. These findings not only highlight the importance of aligning input and output modalities but also emphasise the need to adapt modelling strategies to the inherent limitations of the sensor technologies. Together, these insights provide a robust foundation for bridging the gap between ground and satellite observations, with implications for both data fusion and the scalable monitoring of cloud dynamics.

The ablation study underscores the value of integrating external predictors into the model, which are difficult to derive from image data alone. For instance, the appearance of sky images is heavily influenced by the presence and, more specifically, the position of the sun. This information is critical for solar nowcasting applications and can be readily extracted from sky images using neural networks \citep{palettaECLIPSEEnvisioningCLoud2022} or by correlating solar position with high-intensity pixels \citep{paletta_temporally_2020}. Satellite images, however, do not explicitly contain this information, which explains its usefulness as a predictor in the Descending model (satellite-to-camera) introduced in this work. Similarly, satellite viewing angles and temporal alignment between observations are external factors that the model can implicitly learn from their distribution in the training data. Yet, explicitly providing these variables yields superior performance. We anticipate even greater improvements in the Ascending model (camera-to-satellite) as training datasets expand to include more diverse satellite missions such as Landsat~8 and~9, which cover a broader range of orbits and viewing geometries (Fig.~\ref{fig:viewing_azimuth_vs_zenith_angles}A). The ablation study also highlights the importance of collecting dedicated sky image data that closely aligns with satellite overpasses or, at minimum, maintains high temporal resolution, to minimise mismatches between the two data sources. While the three-dimensional nature of the problem might suggest the need for stereo or multi-camera setups, our findings demonstrate that the method remains effective even with single-camera systems, which are far more widespread \citep{nieOpensourceSkyImage2024}.

Predictions are visibly smoother than the Sentinel-2 reference, a property we attribute to the deterministic, pixel-wise $L_1$ training objective. Given an underdetermined input, many different sharp outputs are plausible, differing in their fine textures, edges and cloud arrangements. The $L_1$ loss targets the conditional median of each pixel, i.e.\ its most central plausible value, which for roughly symmetric multimodal distributions (e.g.\ cloud versus surface) lies between the modes. Moreover, like the $L_2$ loss, it is applied to each pixel independently and therefore ignores the joint structure of the output: even if each pixel takes a plausible value, the resulting configuration need not correspond to any coherent cloud field, so that spatial correlations are lost and the prediction appears soft or grainy rather than crisp. Increasing model capacity was tested during development and led to overfitting on the 432-pair base training set rather than sharper predictions, consistent with the compact architecture adopted here (Sect.~\ref{sec:methods}). Whether a smaller downscaling ratio would recover more high-frequency detail without overfitting remains an open question. The pseudo-samples of the self-training procedure (Sect.~\ref{sec:augmentation_results}) cannot directly provide the additional training data this would require, since they would first have to be regenerated at the higher resolution by a model trained on the same limited set of real pairs. Larger paired datasets, such as the multi-site SolarBench benchmark \citep{nie_solarbench_2026}, would make this possible. A probabilistic or generative (e.g.\ diffusion-based) formulation could plausibly improve perceptual and quantitative fidelity, but typically requires substantially more paired training data than available here -- data-efficient approaches still need on the order of 5000 pairs \citep{NEURIPS2023_e4667dd0}, an order of magnitude above the 432 base pairs used here -- and multiple stochastic samples per prediction, which is undesirable for real-time operation. We leave this to future work once a larger, multi-site training set is available. The radially averaged spatial power spectrum of the test-set predictions quantifies this effect (Sect.~\ref{sec:final_assessment}, Fig.~\ref{fig:power_spectrum}): the predictions of all three architectures retain \SIrange{37}{54}{\percent} of the reference variance at wavelengths above \SI{4}{\kilo\metre}, but only a few percent between 1 and \SI{2}{\kilo\metre} and less than \SI{1}{\percent} below \SI{1}{\kilo\metre}. BlueMirror preserves the most fine-scale structure, retaining about twice the relative power of SegFormer and three times that of U-Net at \SIrange{2}{4}{\kilo\metre} wavelengths, so the smoothing is shared by all architectures rather than specific to BlueMirror, consistent with this interpretation.

A key limitation of the base approach stems from the limited availability of paired sky and satellite images, constrained by the low revisit frequency of LEO satellites. To address this challenge, we leveraged the vast quantities of unpaired sky and satellite data through a semi-supervised learning strategy, effectively augmenting the training dataset. Our results demonstrate that enriching the training set with diverse pseudo-samples improves performance in both cloud masking and TOA reflectance prediction. Notably, the logarithmic relationship between data augmentation and model performance (Fig.~\ref{fig:val_reflectance_vs_perc_sim_images}C--D) suggests that further expansion of the dataset using the substantial pool of unpaired observations could yield even greater gains. In practice, incorporating Sentinel-2 observations over all land surfaces could increase the training set approximately 370\,000 times, while labelling sky images captured between satellite overpasses would augment the dataset by a factor of 3000 (see \ref{section:semisupervised_learning}). Self-training can, in principle, amplify systematic biases already present in the base (432-pair) model, in particular its narrow range of satellite overpass times and viewing geometry (see below) and the over-smoothing discussed above, which a self-trained model could then learn to reproduce as if it were sharp ground truth. This risk is partly mitigated by construction: pseudo-samples are drawn from a much wider range of times of day, seasons and, for the satellite-to-camera direction, locations than the base training set, which should dilute rather than reinforce the base model's narrow-domain biases. Moreover, because pseudo-labels feed both the reflectance and segmentation heads identically, a dominant smoothing bias would be expected to degrade, not improve, segmentation sharpness metrics such as IoU, whereas IoU is instead observed to improve with pseudo-sample fraction (Fig.~\ref{fig:val_reflectance_vs_perc_sim_images}B), evidence against, though not proof against, dominant error amplification. A direct test supports this: corrupting the pseudo-labels with spatially correlated reflectance and cloud-mask errors larger than those of the model generating them changed the validation performance of BlueMirror by at most \SI{1.6}{\percent} (Sect.~\ref{sec:augmentation_results}, Table~\ref{tab:noise}).
Our evaluation of the augmented model demonstrates that it is possible to establish a robust mapping between sky and satellite images. The model effectively predicts the spatial distribution of clouds, even under complex cloud conditions. When compared to the MSG Rapid Scan Service used in solar energy nowcasting \citep{paletta2023omnivision}, our approach achieves a significant improvement in spatiotemporal resolution, from MSG's 5-min intervals and $3\times5$\,km pixel resolution at the camera location to 30-s intervals and a model-output grid spacing of \SI{156.25}{\metre} (downscaled from native decametric/\SI{10}{\metre} resolution for computational efficiency, Sect.~\ref{sec:methods}), and inference itself takes under a second per scene, since prediction is a single deterministic forward pass with no sampling. However, given the native resolution of sky images (e.g. $1024\times1024$ pixels) and LEO satellite imagery (e.g. \SI{10}{\metre} for Sentinel-2), there remains potential to refine the model's granularity by an order of magnitude. A further advantage of this method is its consistent spatial resolution, independent of camera location, unlike geostationary satellites, whose resolution degrades substantially toward the edges of their field of view (e.g. from \SI{3}{\kilo\metre} at nadir to over \SI{8}{\kilo\metre} for MSG \citep{kallio2020global}). A quantitative, pixel-wise comparison with MSG cloud imagery is, however, not meaningful here: geostationary and LEO sensors observe clouds under very different viewing angles, so that the same cloud is projected at different ground positions depending on its height (parallax), which would conflate genuine skill differences with this geometric mismatch. Comparing the surface solar irradiance products derived from both sources against ground measurements, where cloud height and parallax are accounted for within the retrieval, is the appropriate way to benchmark them and is left for a future study. While qualitative examples and density plots reveal challenges in accurately predicting cloud reflectivity from ground-based observations, a potential limitation for surface solar irradiance retrieval, the overall performance remains robust.

The self-training procedure exposes the Ascending model to sky images across the full 07:00--20:00\,UTC daylight range (Sect.~\ref{sec:augmentation_method}), widening the diversity of solar geometry seen on the input side well beyond the $\sim$11:00\,UTC Sentinel-2 overpass. The satellite-side targets, however, originate exclusively from Sentinel-2's fixed overpass time, so this dataset cannot directly establish whether skill is maintained away from $\sim$11:00\,UTC, since doing so directly would require training and evaluation targets from missions with more varied overpass times. Validating surface solar irradiance (GHI) maps derived from BlueMirror predictions throughout the day against ground measurements, in the follow-up study discussed below, will provide more direct insight into this generalisation across the day. Similarly, the sky images are projected at a fixed cloud height $H=\SI{2}{\kilo\metre}$ as a geometric prior (Sect.~\ref{sec:methods}), while the mapping to the satellite perspective is learned by the network; a sensitivity analysis of the results to $H$, stratified by scene type (clear, partly cloudy, overcast and multilayer, Sect.~\ref{sec:methods}), is a natural next step to quantify how well this learned mapping adapts across cloud heights, in particular for multi-layer and high-cloud scenes. Beyond the self-training approach, enhancing the model's adaptability to other camera systems \citep{nieOpensourceSkyImage2024} and satellite sensors (e.g. EarthCARE, or the Moderate Resolution Imaging Spectroradiometer, MODIS) would therefore further improve its generalisation capabilities, and also widen the range of solar geometries represented in the satellite-side targets, while improving radiative transfer modelling thanks to 3D cloud models \citep{girtsou_3d_2025}. This effort would align with ongoing advancements in foundation models for sky and satellite imagery, which are increasingly trained on large-scale, diverse datasets \citep{nie_solarbench_2026, jakubik_terramind_2025}. Because both sky cameras and Sentinel-2 observations are available worldwide, the approach is inherently geography-agnostic, and validating it across diverse climate zones and camera hardware using a multi-site benchmark such as SolarBench \citep{nie_solarbench_2026} is the logical next step toward establishing the regional and operational scalability suggested, but not yet demonstrated, by the present single-site results, and toward the global fleet of solar assets it could ultimately support \citep{song2026global}. Together, these developments hold significant promise for refining the robustness and scalability of the BlueMirror method to regional solar power modelling.

A direct application of this work to solar energy lies in combining the georeferenced cloud products generated by BlueMirror with surface solar irradiance retrieval algorithms. HeLEOsat \citep{vanNeerbos2026HeLEOsat} adapts the Heliosat cloud-index concept to LEO imagery: a reflectance-derived cloud index, cloud detection from the same sensor-independent segmentation model used here \citep{francisSensorIndependentCloud2024}, stereo-based cloud-height estimates, and solar--satellite geometry are combined to modulate clear-sky global horizontal irradiance, validated against ground pyranometer networks at two independent sites, enabling surface solar irradiance retrieval at decametric resolution. Since BlueMirror produces cloud masks and reflectance maps in Sentinel-2-like geometry, it provides a natural input to such algorithms, with the potential to enable continuous irradiance map estimation at resolutions far exceeding operational satellite solar services such as the CAMS Radiation Service \citep{CAMS_solar_radiation_2020}. Alternatively, the model architecture can be adapted to predict high-resolution irradiance maps directly from sky camera images, integrating cloud field modelling and irradiance retrieval implicitly into a single end-to-end pipeline. Continuous, solar-relevant targets such as the cloud transmittance or the clearness index, or even surface solar irradiance itself, could also be predicted directly by BlueMirror. We leave this to a follow-up study combining the present approach with the surface and cloud properties derived from Sentinel-2 with the HeLEOsat method \citep{vanNeerbos2026HeLEOsat}, which will allow a more detailed analysis. Both current approaches represent concrete near-term pathways from the cloud field monitoring introduced here to quantitative solar resource assessment, with applications ranging from rooftop PV and agrivoltaics to distributed solar farm management, though we emphasise that this paper validates the sky-camera-to-satellite cloud-field mapping in isolation, and that quantifying end-to-end GHI accuracy against ground pyranometers and against operational Heliosat/CAMS products is the subject of a planned follow-up study once both building blocks have been independently validated. Furthermore, while the present work focuses on the concurrent prediction task (synthesising the satellite view matching the current sky camera observation), the proposed architecture can be adapted to forecast future cloud field states by conditioning the model on images acquired prior to the target time, providing a direct route to regional solar irradiance nowcasting.

\section{Conclusions}
\label{sec:conclusions}

The spatiotemporal resolution of existing solar products derived from satellites or sky cameras remains a bottleneck for the wide-scale integration of solar energy. This work presents BlueMirror, a neural network that maps ground-based sky-camera images to high-resolution, georeferenced cloud fields resembling those of low Earth orbit (LEO) satellites, learned through an encoder--decoder architecture trained on concurrent top-down and bottom-up cloud observations. On an independent, year-long test set, the model reaches a reflectance correlation of 0.85 and a cloud-mask F1 score of 0.90, with an error that increases approximately linearly with distance from the camera system up to \SIrange{8}{9}{\kilo\metre}. The diversity of ground sensors and LEO missions offers substantial potential for further enhancing regional cloud models: this method creates opportunities to incorporate data from expanding sky-camera networks, opening new avenues for scalable and adaptive cloud monitoring, and thus regional solar power modelling. The cloud fields produced by BlueMirror could serve directly as inputs to surface solar irradiance retrieval algorithms, or the model could be adapted to predict present or future irradiance maps directly from sky camera images. This paves the way to a complete pipeline, from distributed ground sensors to high-resolution solar resource maps, for the operational management of solar energy systems. This work aims to demonstrate the concept, and the approach was validated at a single site with a single satellite mission. Its generalisation to other climates and camera hardware remains to be demonstrated, and extending the training and evaluation to a multi-site, multi-climate dataset is the natural next step. Future studies could also integrate observations from other satellite missions and constellations, widening the range of overpass times and viewing geometries available for training and evaluation.

\appendix

\section{Supplementary information}
\label{section:data}

\subsection{Satellite data}
\label{section:sentinel2}

The satellite data used in this study originate from Sentinel-2, a European wide-swath, high-resolution, multi-spectral imaging mission. The twin satellites (S2A and S2B) fly in the same orbit but phased at \SI{180}{\degree} to achieve a higher revisit frequency of \SI{5}{\day} at the Equator\footnote{A third satellite---S2C---was launched in September 2024.}. The orbital swath width is \SI{290}{\kilo\metre} and the orbital altitude reaches \SI{786}{\kilo\metre}. The position of the satellites is measured by a dual-frequency Global Navigation Satellite System (GNSS) receiver. The revisit time of each satellite is \SI{10}{\day} with a period of \SI{100.6}{\minute}. The local time at descending node is about 10:30\,UTC.

\begin{figure*}[htbp]
\centering
\includegraphics[width=\textwidth]{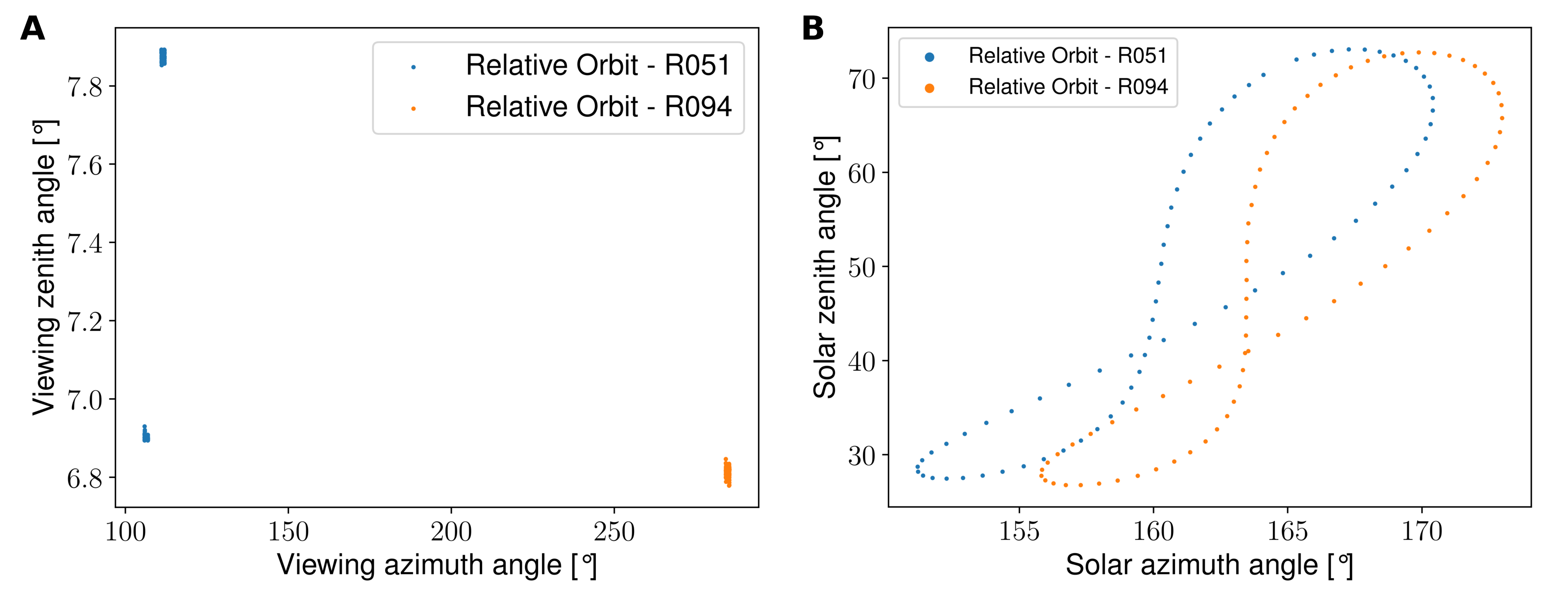}
\caption{Distribution of sun angles from the two orbits in the test set. (A) Satellite viewing angles (azimuth and zenith) grouped by relative orbit. (B) Solar azimuth and zenith angles.}
\label{fig:viewing_azimuth_vs_zenith_angles}
\end{figure*}

The location of interest for this study, i.e. SIRTA atmospheric station, is observed more frequently than points at the Equator due to its higher latitude (\SI{48.7}{\degree}\,N, \SI{2.2}{\degree}\,E). Indeed, the swath width of \SI{290}{\kilo\metre} is such that two orbits cover that site: R051 and R094. Figure~\ref{fig:viewing_azimuth_vs_zenith_angles}A and~\ref{fig:viewing_azimuth_vs_zenith_angles}B show the range of solar and satellite viewing angles corresponding to all samples acquired in 2024 (test set).

\subsubsection{Reflectance values}

The MultiSpectral Instrument (MSI) on-board Sentinel-2 satellites is a push-broom sensor measuring the Earth's reflected radiance in 13 spectral bands from visible to near infrared (VNIR) and short-wave infrared (SWIR): four bands at \SI{10}{\metre}, six bands at \SI{20}{\metre} and three bands at \SI{60}{\metre} spatial resolution. The second band (B02) used in this study has a central wavelength of about \SI{492}{\nano\metre}, a bandwidth of \SI{65}{\nano\metre} and a spatial resolution of \SI{10}{\metre} on the ground. This work uses the Level-1C (L1C) product corresponding to TOA reflectance images. The Level-1C product is obtained by using a Digital Elevation Model (DEM) to project the image in cartographic geometry \citep{copernicus_dem}. The link between the digital number (DN) of each pixel of Sentinel-2 tiles and the corresponding TOA reflectance value are described by Eqs.~(\ref{equ:reflectance_before_PB0400}) and~(\ref{equ:reflectance_after_PB0400}):

\begin{equation}
    \text{reflectance} = \frac{\text{DN}}{10^4} \quad \text{(until Processing Baseline 04.00)}
    \label{equ:reflectance_before_PB0400}
\end{equation}

\begin{equation}
    \text{reflectance} = \frac{\text{DN}-10^3}{10^4} \quad \text{(since Processing Baseline 04.00)}
    \label{equ:reflectance_after_PB0400}
\end{equation}

Satellite viewing and sun angles are both provided in the metadata of the Sentinel-2 tiles. From the processing baseline 02.07 (November 2018), the tile sensing time reported in the metadata corresponds to the average acquisition time of all relevant pixels.

\subsubsection{Cloud masks}

\begin{figure*}[htbp]
\centering
\includegraphics[width=\textwidth]{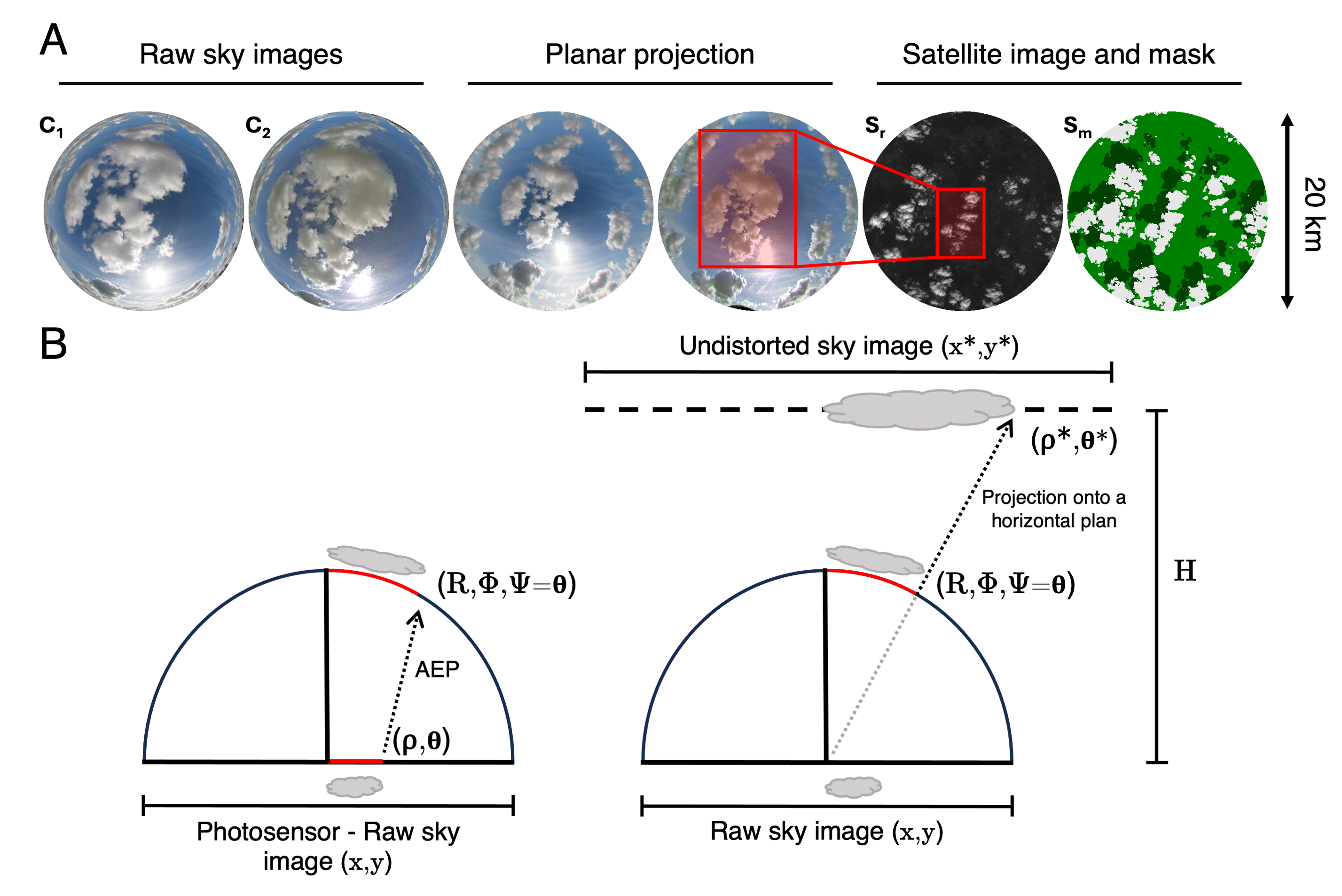}
\caption{Sky image undistortion via an azimuthal equidistant projection (AEP) increases the visual similarity with satellite observations. (A) Raw sky images, sky images projected onto a horizontal plane, concomitant satellite view and corresponding cloud mask \citep{francisSensorIndependentCloud2024} (the raw sky and satellite images were acquired on 15 October 2023 at 11:00\,UTC). (B) Overview of the unwrapping method mapping 2D pixel coordinates to angular coordinates via AEP. Objects are projected onto a horizontal plane parallel to the ground. Adapted from \citet{palettaVisionBasedSolarForecasting2024}.}
\label{fig:projection_example}
\end{figure*}

Predicting segmented scenes in addition to TOA reflectance values offers multiple advantages. Firstly, the semantic information and in particular the location of cloud shadows is beneficial for solar applications and challenging to derive from predicted reflectance values (Fig.~\ref{fig:projection_example}). Secondly, segmentation masks are less impacted by the surface characteristics, unlike reflectance maps which incorporate both surface and cloud albedo. Finally, segmentation products are more consistent across satellite types than reflectance maps that are imager- and band-dependent. Working with cloud masks would therefore facilitate the integration of observations from other satellite missions.

To push this reasoning further, the cloud masking algorithm used for the segmentation task was selected because of its sensor independence. More specifically, the SEnSeI-v2 model can be used on a range of multispectral band combinations, alongside synthetic aperture radar (SAR) and DEM inputs, without retraining \citep{francisSensorIndependentCloud2024}. In practice, the physical characteristics of the sensors are encoded into a descriptor vector including the minimum and maximum wavelength, as well as particular sensing types such as multispectral, SAR, or thermal imagery. Adapted from SegFormer \citep{xieSegFormerSimpleEfficient2021a}, the SEnSeI-v2 model was shown to achieve state-of-the-art performance across various input types.

\subsection{Sky images}
\label{section:skyimages}

The SIRTA atmospheric station is equipped with two hemispherical sky cameras. The first model is an EKO SRF-02 camera installed on the roof of a building since 2015 with an acquisition frequency of 1 or \SI{2}{\minute}. The second device is a SteadySun camera operational since June 2022 with an acquisition frequency of \SI{30}{\second}.

\subsubsection{Corrections of the fish-eye distortion}

To increase the visual similarity between ground-level cloud field observations and satellite views, sky images are projected onto a fixed-height horizontal rectangular grid (see Fig.~\ref{fig:projection_example}A). The distortion caused by fish-eye lenses can be modelled by an azimuthal equidistant projection, which maintains angular distances \citep{berneckerContinuousShorttermIrradiance2014a} (Fig.~\ref{fig:projection_example}B).

The set of equations describing the transformation from the cartesian coordinates ($x$, $y$) corresponding to the photosensor pixels to polar coordinates ($\rho$, $\theta$) are presented in Eqs.~(\ref{equ:cartesian_to_polar_1}) and~(\ref{equ:cartesian_to_polar_2}). For simplicity, the origin ($x_0$, $y_0$) of both coordinate systems is located at the centre of the camera sensor.

\begin{equation}
    \rho = \sqrt{x^2 + y^2}
    \label{equ:cartesian_to_polar_1}
\end{equation}

\begin{equation}
    \theta = \arctan{\frac{y}{x}}
    \label{equ:cartesian_to_polar_2}
\end{equation}

Equations~(\ref{equ:polar_spheric_coordinates_1}) and~(\ref{equ:polar_spheric_coordinates_2}) highlight the link between polar ($\rho$, $\theta$) and spherical ($R$, $\phi$, $\psi$) coordinates dictated by the azimuthal equidistant projection.

\begin{equation}
    \cos \frac{\rho}{R} = \sin \phi_0 \: \sin \phi + \cos \phi_0 \: \cos \phi \: \cos (\psi - \psi_0)
    \label{equ:polar_spheric_coordinates_1}
\end{equation}

\begin{equation}
    \tan \theta = \frac{\cos \phi \: \sin (\psi - \psi_0)}{\cos \phi_0 \: \sin \phi - \sin \phi_0 \: \cos \phi \: \cos (\psi - \psi_0)}
    \label{equ:polar_spheric_coordinates_2}
\end{equation}

The reference axis is defined by $\phi_0$ and $\psi_0$. $\phi_0$ equals $\pi/2$ if the camera is facing upwards, and $\psi_0$ can be arbitrary set to 0, which simplifies Eqs.~(\ref{equ:polar_spheric_coordinates_1}) and~(\ref{equ:polar_spheric_coordinates_2}) to Eq.~(\ref{equ:polar_spheric_coordinates_3}) and~(\ref{equ:polar_spheric_coordinates_4}), respectively:

\begin{equation}
    \rho = R \left(\frac{\pi}{2}-\phi \right) \quad \text{or} \quad \phi = \frac{\pi}{2} - \frac{\rho}{R}
    \label{equ:polar_spheric_coordinates_3}
\end{equation}

\begin{equation}
    \psi = \theta
    \label{equ:polar_spheric_coordinates_4}
\end{equation}

Following this, the different angular directions of the hemisphere ($\phi$, $\psi$) are intersected with a horizontal plane using a polar coordinate system ($\rho^*$, $\theta^*$) to obtain the projection of the cloud field onto a rectangular regular grid assuming a fixed cloud height $H$ (Eq.~\ref{equ:projection_1} and~\ref{equ:projection_2}), set to $H=2$\,km throughout this study (Sect.~\ref{sec:methods}).

\begin{equation}
    \rho^* = H \: \tan{\phi}
    \label{equ:projection_1}
\end{equation}

\begin{equation}
    \theta^* = \psi = \theta
    \label{equ:projection_2}
\end{equation}

Using the trigonometric formula described in Eq.~(\ref{equ:actan_cos}), the projection of each pixel ($x$, $y$) on the plane ($x^*$, $y^*$) can therefore be summarised by Eqs.~(\ref{equ:summary_x}) and~(\ref{equ:summary_y}).

\begin{equation}
    \arctan{\cos{z}} = \frac{1}{\sqrt{1 + z^2}} \quad \text{with} \quad z = \frac{y}{x}
    \label{equ:actan_cos}
\end{equation}

\begin{equation}
    x^* = H \: \tan\left(\frac{\pi}{2} - \frac{\sqrt{x^2+y^2}}{R}\right) \frac{x}{\sqrt{x^2+y^2}}
    \label{equ:summary_x}
\end{equation}

\begin{equation}
    y^* = H \: \tan\left(\frac{\pi}{2} - \frac{\sqrt{x^2+y^2}}{R}\right) \frac{y}{\sqrt{x^2+y^2}}
    \label{equ:summary_y}
\end{equation}

The resulting transformation depicted in Fig.~\ref{fig:projection_example} highlights the similarity between rectified sky images and satellite views.

\subsection{Potential of data augmentation via self-training}
\label{section:semisupervised_learning}

Assuming that the sky camera system covers a surface of about $20\times20$\,km on the ground compared to about 149 million km$^2$ for the land surfaces systematically imaged by Sentinel-2 (the open ocean is not covered), and that each area is revisited at the same frequency as SIRTA (in practice, the revisit time is latitude-dependent), labelling Sentinel-2 data over all land surfaces has the potential to increase the training data by a factor of roughly 370\,000. Similarly, using the Ascending model $\mathcal{A}$ to generate additional pseudo-labels based on all the sky images collected minutely for \SI{10}{\hour} per day between each Sentinel-2 revisit (i.e. \SI{5}{\day}) results in a dataset increase by a factor of 3000 compared to only considering perfect matches between sky camera and satellite observations.

\section*{Data availability}

The code and data used in this study will be made openly available upon publication.

\section*{CRediT authorship contribution statement}

Q.~Paletta: Conceptualisation, Methodology, Data curation, Formal analysis, Validation, Visualisation, Writing -- original draft. M.~Aragon: Formal analysis, Writing -- review \& editing. P.~Naylor: Methodology, Formal analysis, Visualisation, Writing -- review \& editing. M.~Eisinger: Formal analysis, Visualisation, Writing -- review \& editing.

\section*{Declaration of generative AI and AI-assisted technologies in the manuscript preparation process.}

During the preparation of this manuscript the authors used AI tools to help with editing and proofreading, and to assist in generating code for data processing, model training, analysis and figure preparation. After using these tools, the authors reviewed the article and take full responsibility for the content of the publication.

\section*{Acknowledgments}

The authors acknowledge SIRTA for providing the data used in this study. This research was supported by the ESA $\Phi$-lab at the European Space Research Institute (ESRIN) and the ESA Climate Office at the European Centre for Space Applications and Telecommunications (ECSAT) of the European Space Agency (ESA). We thank Casper Fibaek for his help to use the buteo library to process geospatial raster data, Alistair Francis for sharing his cloud segmentation model SEnSeI-v2, as well as Mikolaj Czerkawski for helpful discussions, James Wheeler for the IT support and Aleksandra Marconi for providing comments on the manuscript.

\bibliographystyle{elsarticle-num-names}

\end{document}